\documentclass{article}

\usepackage{microtype}
\usepackage{graphicx}
\usepackage{subcaption}
\usepackage{booktabs} 
\usepackage{tabularx}

\usepackage{float}
\usepackage{hyperref}
\usepackage{xcolor} 
\usepackage{tcolorbox}

\usepackage{enumitem}

\usepackage[preprint]{icml2026}
\usepackage{amsmath}
\usepackage{amssymb}
\usepackage{mathtools}
\usepackage{amsthm}

\usepackage[capitalize,noabbrev]{cleveref}

\providecommand{\new}[1]{\textcolor{blue}{#1}}

\theoremstyle{plain}

\theoremstyle{definition}

\theoremstyle{remark}

\newcommand{\cont}[1]{\textit{#1}}

\usepackage[textsize=tiny]{todonotes}

\icmltitlerunning{Beyond Chance: Measuring and Reducing Within-Task Forgetting in RLVR}

\begin{document}

\makeatletter
\renewcommand{\printAffiliationsAndNotice}[1]{\global\icml@noticeprintedtrue%
  {\let\thefootnote\relax\footnotetext{\hspace*{-\footnotesep}%
      Correspondence to: \mbox{\icmlcorrespondingauthor@text}.
      \ificmlshowauthors\\Code: \href{https://github.com/zhijie-os/beyond-chance}{\texttt{github.com/zhijie-os/beyond-chance}}.
            \fi

      \ \\
      \Notice@String
    }%
  }%
}
\makeatother

\twocolumn[
  \icmltitle{Beyond Chance: Measuring and Reducing Within-Task Forgetting in RLVR}

  \icmlsetsymbol{equal}{*}

  \begin{icmlauthorlist}
    \icmlauthor{Zhijie Xia}{}$^{1,2}$\quad
    \icmlauthor{Samuel Oliveira}{}$^{1,2}$\quad
    \icmlauthor{Haruto Tanaka}{}$^{1,2}$\quad
    \icmlauthor{A.\ Rupam Mahmood}{}$^{1,2,3}$
  \end{icmlauthorlist}

    \begin{center}
      $^1$University of Alberta \quad $^2$Amii\quad $^3$Canada CIFAR AI Chair\\
      {\small\texttt{\{zhijie.xia, sdolivei, haruto, armahmood\}@ualberta.ca}}
    \end{center}
  \icmlcorrespondingauthor{Zhijie Xia}{zhijie.xia@ualberta.ca}
  \icmlkeywords{Machine Learning, ICML}
  \vskip 0.3in
    ]

\printAffiliationsAndNotice{}  

\begin{abstract}
Recent work has found models trained with Reinforcement Learning with Verifiable Rewards (RLVR) forget what they learned during training within the same run. 
We propose a new measurement that counts this within-task forgetting, while accounting for the sampling error of prompt completions. 
Our measurement confirms that forgetting occurs when training using Dr.\ GRPO with the default learning rate of verl. 
It detects no forgetting while validation accuracy makes the first 90\% of its gain, and most of the forgetting builds up after accuracy has plateaued. 
We investigate whether imposing a KL penalty reduces forgetting, and find that holding the policy close to its plateau weights reduces forgetting but reduces further learning just as much. 
To study the causes of such forgetting, we split each optimizer step into an expected update and update noise. 
By freezing Adam's second moment and varying the expected update and the update noise independently, we find that forgetting grows in proportion to the update-noise variance. 
We turn these findings into a fixed-compute method called Adaptive Group Number (AGN). 
AGN moves answers from prompts that carry no gradient to prompts that still carry learning signal to reduce the update noise, and estimates the change in Adam's second moment to prevent Adam's renormalization from scaling the update noise back up. 
At three times the default learning rate, AGN removes two thirds of the forgetting on Qwen3-0.6B and achieves 2.4 points higher accuracy on the validation set under Dr.~GRPO. 
AGN also forgets less on Qwen3-1.7B and Llama-3.2-1B-Instruct, and under PPO and~DAPO.
\end{abstract}

\section{Introduction}

Reinforcement learning with verifiable rewards (RLVR) has become the standard way to improve the reasoning of language models~\cite{lambert2024tulu, guo2025deepseek}. 
OpenAI's o1~\citep{jaech2024openai,openai2024learning} showed that large-scale reinforcement learning encouraged the model to create long chains of thought (reasoning traces), significantly improving its performance on competition mathematics and programming.
DeepSeekMath~\citep{shao2024deepseekmath} introduced GRPO, the canonical algorithm for learning based on verifier-based outcome rewards in language models. 
Dr.~GRPO~\citep{liu2025understanding} and DAPO~\citep{yu2026dapo} refined the GRPO objective, achieving improvements in performance, and many models, such as Qwen3~\citep{yang2025qwen3}, are trained with GRPO.

RLVR's gains have been questioned by recent findings on two kinds of forgetting. 
The first kind of forgetting is a loss of what the base model could do before training, often manifesting as entropy collapse~\citep{cui2025entropy} and a drop of pass@$k$ for large $k$, below the base model's~\citep{yue2026does}. 
The second kind of forgetting relates to the model forgetting the questions it learned earlier within the same run~\citep{li2026temporal, qin2026learning, shen2026endogenousforgettingrlposttraining}. 
We call the second kind of forgetting \textit{within-task forgetting}, and this paper focuses on it.
Within-task forgetting can hinder accuracy after the plateau: the questions the model forgets can cancel the ones it still learns, so accuracy flattens or falls in the later part of training.

Prior work has reported within-task forgetting in different configurations~\citep{li2026temporal, qin2026learning}. 
However, such measurements do not explicitly take into account the sampling error induced by having to sample completions from a language model. 
To confirm that within-task forgetting exists beyond what sampling error can induce, we propose a new measurement that explicitly accounts for the spurious changes in performance observed when re-sampling from the same model, which we call \textit{chance}.
Using our measurement, we confirm that forgetting exists at verl's default learning rate of Dr.~GRPO.
Furthermore, no forgetting was detected while RL makes the first 90\% of validation accuracy gain, and most of the forgetting builds up after accuracy has plateaued. 
We detect no forgetting at half the default rate ($5\times 10^{-7}$), a small amount of forgetting at the default rate ($10^{-6}$), and more than ten times that amount at three times the default rate ($3\times 10^{-6}$).
This is consistent with our finding that forgetting tracks the update noise, since a smaller learning rate shrinks the update noise.
We also test whether the KL distance, often linked to forgetting~\citep{shenfeld2026rl}, helps account for our measurement of within-task forgetting, by holding the policy close to its plateau weights with a KL penalty.
We observe that the KL penalty reduces forgetting, but it also reduces further learning. 
To understand what causes forgetting within each update, we decompose Adam's update~\citep{kingma2014adam} into an expected update and update noise, fix Adam's second moment, and start new training runs from step 100 of Qwen3-0.6B runs with learning rate $3\times10^{-6}$, while varying the expected update and the update noise independently.
Our results lead us to conclude that forgetting grows with the update noise.

Informed by this finding, we propose Adaptive Group Number (AGN), a method applicable to several RLVR algorithms that switches on near the plateau and keeps the base algorithm's budget of answers, to reduce within-task forgetting. 
AGN dynamically reallocates the budget of answers from prompts that carry no gradient to prompts that still carry learning signal to reduce the update noise. 
AGN also keeps an estimate of the change in Adam's second moment and uses it in the optimizer step, which prevents Adam's normalization from scaling the update noise back up.
At three times the default learning rate ($3\times10^{-6}$), where the forgetting is severe, AGN removes two thirds of the forgetting on Qwen3-0.6B under Dr.~GRPO and ends with 2.4 points higher accuracy on the validation set. 
It forgets less in all five settings we test (Dr.~GRPO on Qwen3-0.6B, Qwen3-1.7B and Llama-3.2-1B-Instruct, and PPO and DAPO on Qwen3-0.6B), and also ends with higher accuracy under PPO on Qwen3-0.6B and under Dr.~GRPO on Llama-3.2-1B-Instruct.

In summary, our contributions are:
\begin{enumerate}[itemsep=2pt, parsep=0pt, topsep=0pt]
    \item \textbf{A measurement of within-task forgetting that accounts for sampling error.}
    A re-evaluation of the same weights is detected as forgetting using prior work's measurements, due to sampling error. 
    Thus we propose a measurement that separates the sampling error from the forgetting count, so that the count reads as forgetting beyond sampling error (chance).
    \item \textbf{An account of when and how much forgetting occurs during training.}
    We confirm that forgetting exists when training using Dr.~GRPO at verl's default learning rate, and that a larger learning rate increases forgetting.
    Most of the forgetting we detect happens after validation accuracy has plateaued, and it accumulates from there.
    \item \textbf{A test of the KL penalty as a fix for within-task forgetting.} 
    We test whether keeping the KL distance small reduces forgetting.
    A KL penalty holds the policy 37 times closer to its plateau weights than training without it, and reduces the forgetting beyond chance from 5.1 to 0.9 questions per window (Qwen3-0.6B, $3\times10^{-6}$).
    However, the KL penalty reduces learning just as much, and thus we do not consider it a viable solution.
    \item \textbf{Within-task forgetting tracks the update noise.}
    In a designed experiment, we hold Adam's second moment fixed and continue runs from a checkpoint past the plateau (Qwen3-0.6B, $3\times10^{-6}$). 
    We then vary the expected update and the update noise independently. 
    We find that the forgetting tracks the update noise. 
    To our knowledge, this is the first experiment in RLVR that separates the two parts of an update, and the first to tie within-task forgetting to the update noise.
    \item \textbf{Adaptive Group Number (AGN): a fixed-compute method that reduces within-task forgetting.}
    AGN builds on this finding and cuts the update noise within the base algorithm's budget of answers.
    From a switch near the plateau, AGN moves answers from prompts that carry no gradient to prompts that still carry learning signal, with a second-moment correction.
    AGN forgets less than the base algorithm in all five settings we test, and ends with higher accuracy under Dr.~GRPO on Qwen3-0.6B and Llama-3.2-1B-Instruct, and under PPO on Qwen3-0.6B.
\end{enumerate}

\section{Preliminaries}

\subsection{Reinforcement Learning with Verifiable Rewards}

\paragraph{GRPO and Dr.~GRPO.}
DeepSeekMath~\cite{shao2024deepseekmath} introduced the GRPO algorithm, which drops PPO's~\cite{schulman2017proximal} critic and uses the group mean reward as the baseline, so no second network of the policy's size is trained.
% Since then it has become the common choice for RLVR.
\citet{liu2025understanding} identified two biases in its objective and proposed Dr.~GRPO, which removes them.
Let $\pi_\theta$ be the policy with weights $\theta$ and $\mathbf{o}_1,\ldots,\mathbf{o}_G$ a group of $G$ answers sampled for prompt $\mathbf{q}$ from the old policy $\pi_{\theta_{\text{old}}}$.
We write both objectives in one form,
\begin{align}
\mathcal{J}(\theta)
&=\frac{1}{G}\sum_{i=1}^{G}\frac{1}{\ell_i}\sum_{k=1}^{|\mathbf{o}_i|}
\min\!\Big[\,r_{i,k}(\theta)\,\hat A_{i},\notag\\
&\qquad\quad\operatorname{clip}\big(r_{i,k}(\theta),\,1-\epsilon,\,1+\epsilon\big)\,\hat A_{i}\Big],\label{eq:grpo}\displaybreak[0]\\
r_{i,k}(\theta)
&=\frac{\pi_\theta(o_{i,k}\mid\mathbf{q},\mathbf{o}_{i,<k})}
       {\pi_{\theta_{\text{old}}}(o_{i,k}\mid\mathbf{q},\mathbf{o}_{i,<k})},\notag\displaybreak[0]\\
\hat A_{i}
&=\frac{1}{\sigma}\Big(R(\mathbf{q},\mathbf{o}_i)-\frac{1}{G}\sum_{j=1}^{G}R(\mathbf{q},\mathbf{o}_j)\Big).\notag
\end{align}
Here, $o_{i,k}$ is token $k$ of answer $\mathbf{o}_i$, $\mathbf{o}_{i,<k}$ its preceding tokens, $|\mathbf{o}_i|$ the answer's length, $R$ the reward, $\hat A_i$ the answer's advantage, $r_{i,k}$ the token probability ratio between the current and old policies, and $\epsilon$ the clipping threshold.
GRPO sets the length normalizer $\ell_i=|\mathbf{o}_i|$ and the reward normalizer $\sigma=\operatorname{std}\big(\{R(\mathbf{q},\mathbf{o}_j)\}_{j=1}^{G}\big)$.
The first punishes a long wrong answer less per token than a short one (the length bias), and the second up-weighs the easiest and hardest prompts (the difficulty bias)~\citep{liu2025understanding}. 
Dr.~GRPO removes both: it sets $\sigma=1$ and replaces $\ell_i$ by a constant that is the same for every answer, the generation budget in \citet{liu2025understanding} and 2,048 tokens in our runs.

Both algorithms sample $G$ answers per prompt and give each answer the advantage of its reward against the group mean. 
Every token of the answer is moved with that weight, up for a correct answer and down for a wrong one.
A group whose answers are all correct or all wrong has zero advantage and contributes no gradient, and we call such a prompt \textit{decided}. 
A prompt with a mix of correct and wrong answers contributes gradient, and we call it \textit{undecided}.

In this work, we follow the Dr.~GRPO recipe, with $G = 8$, no KL penalty ($\beta = 0$) except where stated, and no entropy bonus. 
Our PPO and DAPO runs also use no KL penalty and no entropy bonus.

\subsection{Within-task forgetting in RLVR}

Forgetting has mostly been studied across tasks: when a model is trained on a new task, it loses performance on tasks it had learned before~\cite{mccloskey1989catastrophic, kirkpatrick2017overcoming}. 
In LLM fine-tuning, this is reduced with a KL penalty towards the base model~\cite{ouyang2022training, shao2024deepseekmath}, a moving reference model~\cite{gorbatovski2025learn} or weight interpolation~\cite{wortsman2022robust, lin2024mitigating}, and RL's Razor~\cite{shenfeld2026rl} predicts it from the forward KL from the base model.
We test whether this distance account carries over within a task (Section~\ref{subsec:kl_distance}).

In reinforcement learning, losing what was previously learned has often been framed as interference between updates~\cite{bengio2020interference, liu2020towards}.
This phenomenon has also been observed in RLVR.
\citet{li2026temporal} count questions whose greedy answer is correct at some checkpoint and wrong at the final one, and recover performance by sampling across checkpoints. 
\citet{qin2026learning} count questions whose 8 sampled answers are all correct at one checkpoint and not at a later one, and replay them. 
Neither count is compared with what an unchanged model would produce, and the count of \citet{li2026temporal} grows with the number of checkpoints evaluated. 
In our setup, the counts of both \citet{li2026temporal} and \citet{qin2026learning} can report forgetting even when the weights have not changed (Appendix~\ref{app:allcorrect}). 
We therefore propose a count that reports only the forgetting beyond what sampling error alone would produce (Section~\ref{sec:measurement}).

Concurrent with our work, \citet{shen2026endogenousforgettingrlposttraining} also measure this forgetting and account for sampling error.
They attribute the forgetting to the drift that the policy induces in its own training data.
They propose a replay using earlier correct answers, while ReMind~\citep{qin2026learning} replays earlier solved prompts.
However, they test the drift explanation directly only in supervised fine-tuning, not in RL.
In RL, we show that forgetting grows with the update-noise variance at the same expected update (Section~\ref{subsec:update_noise}) and propose a method that reduces forgetting without adding answers to the update.

\subsection{Dynamic Sampling in RLVR}
Several methods in RLVR re-allocate compute across prompts or answers to make training more efficient.
DAPO~\cite{yu2026dapo} drops the decided prompts from the gradient and draws new prompts until the batch is full of undecided ones, which costs extra generation.
GRESO~\cite{zheng2026act} skips prompts predicted to be uninformative from their reward history, whereas \citet{bae2026online} keep prompts of intermediate difficulty with an online filter, and SEC~\cite{chen2025self} picks problem categories with a bandit based on the absolute advantage. 
These methods change which prompts are sampled but keep $G$ answers per prompt. 
Other methods change how many answers each prompt gets. 
Reinforce-Ada~\cite{xiong2025reinforce} gives harder prompts more answers until every prompt has an informative signal, and Knapsack RL~\cite{li2025knapsack} splits a budget over prompts from their estimated success rates. 
SPEED-RL~\cite{zhang2025speed} uses the same screen as AGN: it tests each prompt with a few answers and keeps only the prompts that appear undecided. 
Unlike AGN, it then draws new prompts until the batch is full, and its aim is wall-clock speed. 
VIP~\cite{nguyen2026adaptive} is the closest to AGN.
Both split a fixed budget of answers over the prompts of a batch to reduce the variance of the gradient. 
VIP uses predicted pass rates and is always on, while AGN uses a screen and switches on at the plateau.
AGN keeps most of the expected update and cuts the update noise, while VIP gets a larger expected update than the base algorithm and about the same update noise (Appendix~\ref{app:noise_cut}).

\section{Measuring Within-Task Forgetting}
\label{sec:measurement}

Estimating pass rates from sampled answers adds sampling error to a count of forgotten questions.
Even greedy decoding does not always return the same answer in the default setup of vLLM~\citep{kwon2023efficient,he2025nondeterminism}.
For a question whose true pass rate sits near the solved threshold, a plain count reports forgetting about a quarter of the time, even when the model has not changed.
Our measurement handles the sampling error in two ways: a margin on the pass rate drop, and a comparison against \emph{chance}, i.e., the count of forgotten questions that an unchanged model would give due to sampling error.

\paragraph{Pass rate and solved set.}
At a model checkpoint with parameters $\theta_s$ (training step $s$), we sample $n=32$ answers for each question $i$ in a validation set $V$.
We count the number of correct answers as $c_i(s)$.
We estimate the model's pass rate for each question as
\begin{equation}
\hat p_i(s)=\frac{c_i(s)}{n}.
\label{eq:solved}
\end{equation}
With this definition, we introduce the solved set
\begin{equation}
\mathcal{S}(s)=\{\,i\in V:\hat p_i(s)\ge 0.75\,\}
\label{eq:solved_set}
\end{equation}
as the set of questions whose estimated pass rate is at least 0.75,  so a question is considered solved when at least 24 of its 32 answers are correct at a checkpoint.
We store model checkpoints every $\Delta=20$ update steps.

\paragraph{Forgotten and learned questions.}
For two checkpoints $\theta_s$ and $\theta_t$ of the same training run, with $s<t$, the questions forgotten between them are the questions solved at $s$ whose pass rate drops by more than a margin of $0.25$ (at least 9 of 32 answers) at $t$:
\begin{equation}
\mathcal{F}(s,t)=\{\,i\in\mathcal{S}(s):\hat p_i(s)-\hat p_i(t)>0.25\,\}.
\label{eq:forgotten}
\end{equation}
A question that merely crosses 0.75 between the two checkpoints is not counted as \emph{forgotten}.
With the margin, an unchanged question is counted as forgotten at most about 1\% of the time, whatever its pass rate.
Without it, a question near 0.75 would be counted about a quarter of the time, since it is solved at $s$ and unsolved at $t$ half of the time each.

We report two counts.
The first is $|\mathcal{F}(s)|$, with $\mathcal{F}(s)=\mathcal{F}(s,s+\Delta)$, the forgetting between two neighboring checkpoints.
The second is $|\mathcal{F}(t^*,T)|$, the questions solved at the plateau $t^*$ and forgotten by the last checkpoint $T$.
The plateau $t^*$ is the first checkpoint at which validation accuracy has made 95\% of its gain over the run.
Symmetrically, a question is \emph{learned} if it is solved at $t$ and its pass rate has risen by more than 0.25 since $s$.
This is the rule of Equation~\eqref{eq:forgotten} with $s$ and $t$ exchanged.

\paragraph{Chance.}
The margin makes a false count rare but not impossible.
The second protection compares each count with its \emph{chance}, the count that sampling error alone would produce.
If question $i$ did not change between $\theta_s$ and $\theta_t$, we can consider the total $2n$ answers from the two checkpoints to all come from the same model, and thus which checkpoint an answer belongs to would simply be a matter of luck.
We can then pool the $2n$ answers, $K_i=c_i(s)+c_i(t)$ of them correct, and assign them at random into two groups of $n$, one per checkpoint.
The probability that such an assignment makes the question count as forgotten is
\begin{equation}
h(K)=\sum_{a}\frac{\binom{n}{a}\binom{n}{K-a}}{\binom{2n}{K}}\,\mathbf{1}\!\left[\frac{a}{n}\ge 0.75\;\wedge\;\frac{2a-K}{n}>0.25\right],
\end{equation}
where $a$ is the number of correct answers assigned to checkpoint $s$, with the other $K-a$ assigned to $t$.
The fraction is the probability of dealing exactly $a$ correct answers to $s$.
The indicator is 1 when the assignment makes the question forgotten: $a/n$ is its estimated pass rate at $s$, and $(2a-K)/n$ is how much the estimated pass rate $\hat{p}_i$ drops between $s$ and $t$.

We define \emph{chance} as the expected count of forgotten questions produced by sampling error alone:
\begin{equation}
E(s,t)=\sum_{i\in V}h\big(c_i(s)+c_i(t)\big),\qquad E(s)=E(s,s+\Delta).
\label{eq:chance}
\end{equation}
The calculation of \textit{chance} does not require the question's true pass rate.
It only uses the number of correct answers at the two checkpoints. 

We introduce \emph{forgetting beyond chance} $|\mathcal{F}(s,t)|-E(s,t)$, that is, the count of forgotten questions beyond what sampling error can explain.
If no question's true pass rate changed, forgetting beyond chance is zero on average.
The learned count has the same chance, because the random deal treats the two checkpoints equally.

\paragraph{Test.}
We test whether a count is clearly above its chance.
If only sampling error is at work, each question has a small chance of being counted, so the total count is close to a Poisson distribution whose mean is the summed chance.
Our P-value is the probability that this distribution gives a count at least as large as the one observed,
\begin{equation}
\text{P-value} = \Pr\Big[X \ge \textstyle\sum|\mathcal{F}|\Big],
\end{equation}
where $X \sim \mathrm{Poisson}\big(\sum E\big)$ and the sums are over the windows and seeds being compared.
A small P-value means that sampling error alone rarely gives such a count, so some pass rates really fell.
Questions whose pass rate rises cannot cause this.
The chance assumes that a question did not change, so for a rising question it is too high, never too low.
A large P-value means that sampling error alone can give such a count, so forgetting is not detected.
Such a P-value does not show that no forgetting occurred.
Forgetting may be too small to detect, or partly offset because the chance is too high for questions whose pass rate rises.

\begin{table*}[t]
\centering
\small
\begin{tabular}{llcccccc}
\toprule
 & & & Solved at $t^*$ & \multicolumn{2}{c}{$|\mathcal{F}(s)|$ per 20-step window} & \multicolumn{2}{c}{$|\mathcal{F}(t^*,T)|$ per run} \\
\cmidrule(lr){5-6}\cmidrule(lr){7-8}
Model & $\eta$ & $t^*$ & (of 500) & before $t^*$ & after $t^*$ & forgotten / chance & \% of solved \\
\midrule
0.6B & $3\times10^{-6}$\,$^\dagger$ & 20--40   & 262 & 0.50 / 0.84$^\S$ & 7.69 / 0.68 & 24.8 / 0.84 & 9.5 \\
0.6B & $10^{-6}$                    & 340--380 & 303 & 0.68 / 0.82 & 1.23 / 0.65 & 6.0 / 0.64  & 2.0 \\
0.6B & $5\times10^{-7}$             & 460--600 & 298 & 0.60 / 0.88 & 0.72 / 0.69 & 0.8 / 0.68  & 0.3 \\
\midrule
1.7B & $3\times10^{-6}$             & 20--100  & 282 & 0.50 / 0.54$^\S$ & 3.73 / 0.48 & 18.4 / 0.56 & 6.5 \\
1.7B & $10^{-6}$                    & 420--680 & 307 & 0.59 / 0.53 & 0.56 / 0.46 & 3.4 / 0.46  & 1.1 \\
1.7B & $5\times10^{-7}$             & 580--700 & 296 & 0.43 / 0.59 & 0.56 / 0.51 & 0.2 / 0.52  & 0.1 \\
\bottomrule
\end{tabular}
\caption{Within-task forgetting by model and learning rate over 900 steps. $|\mathcal{F}|$: forgotten / chance. $t^*$: range over seeds. Per window: from step 20, seeds pooled. Solved at $t^*$ and $|\mathcal{F}(t^*,T)|$: mean over seeds. \% of solved: forgotten questions as a share of those solved at $t^*$. $^\S$Few windows before an early $t^*$: 4 (0.6B) and 12 (1.7B).}
\label{tab:unsolving}
\end{table*}
\begin{figure*}[!t]
    \centering
    \includegraphics[width=\linewidth]{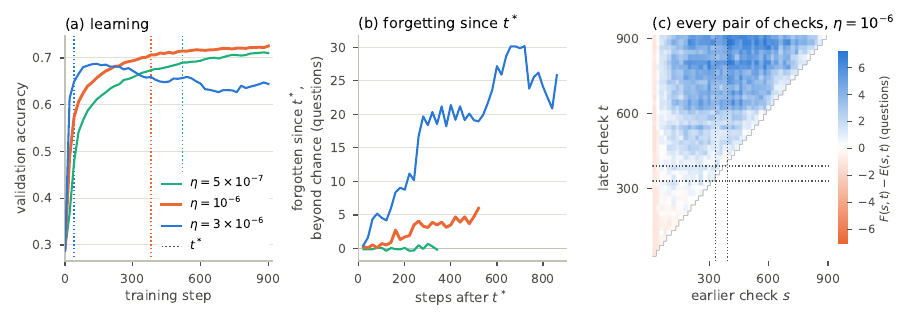}
    \caption{Forgetting beyond chance at three learning rates (Qwen3-0.6B-Base, $\beta=0$, 900 steps, mean of 5 seeds).
(a) Validation accuracy.
Dotted: each rate's $t^*$, the first check with 95\% of the run's accuracy gain.
(b) Forgetting beyond chance since $t^*$ against the steps after each seed's own $t^*$.
(c) $|\mathcal{F}(s,t)|-E(s,t)$ for every pair of checks at $\eta=10^{-6}$.
Dotted: the seeds' $t^*$ (steps 340--380).}
    \label{fig:e1_u}
\end{figure*}

\paragraph{Comparison with prior counts.}
\citet{li2026temporal} count a question as forgotten when its greedy answer is correct at some checkpoint and wrong at the final one.
Their rule can report forgetting where there is none (Appendix~\ref{app:greedy}).
In our setup, it counts 8.4\% of the questions as forgotten over nine evaluations of the same weights with different batch sizes.
Their count also grows with the number of checkpoints evaluated: on the same runs, it rises from 7.7\% with 2 checkpoints to 20.7\% with 41.

\citet{qin2026learning} use sampled answers, as we do.
They count a question as forgotten when all 8 of its answers are correct at one checkpoint and not all are correct at a later checkpoint.
We apply their measurement rule to 8 of our 32 answers, as an exploratory analysis (Appendix~\ref{app:allcorrect_rule}).
Their rule also reports forgetting where there is none: between two checks of the same weights, it counts about 17\% of the questions with all 8 answers correct at the first check as forgotten at the second.
Forgetting beyond chance stays near zero on the same checks: 0.02\% of the solved questions (Table~\ref{tab:allcorrect_same}).
Our count also compares only two checkpoints, so evaluating more checkpoints between them does not change it.

\section{Understanding Within-Task Forgetting}
\label{sec:finding}

\begin{table*}[htp!]
\centering
\footnotesize
\setlength{\tabcolsep}{3pt}
\renewcommand{\arraystretch}{1.15}
\begin{tabular*}{\linewidth}{@{\extracolsep{\fill}}lccccccc@{}}
\toprule
 & KL to $\theta_{100}$ & \multicolumn{2}{c}{Per window, above chance} & \multicolumn{3}{c}{Step 100 $\to$ 300} & Accuracy \\
\cmidrule(lr){3-4}\cmidrule(lr){5-7}
$\beta$ & ($10^{-3}$) & forgotten & learned & forgotten & learned & chance & $100\to300$ \\
\midrule
0     & 33.2 & 5.13 & 5.39 & 19.4 & 20.4 & 0.77 & 0.0 \\
0.001 & 25.0 & 3.77 & 3.99 & 15.4 & 18.0 & 0.74 & $+$0.4 \\
0.005 & 11.0 & 2.97 & 3.05 & 10.2 & 12.8 & 0.75 & $+$0.6 \\
0.01  & 6.7  & 2.70 & 2.48 & 6.6  & 6.2  & 0.69 & $+$0.4 \\
0.05  & 2.2  & 1.84 & 1.92 & 2.8  & 5.2  & 0.70 & $+$0.7 \\
0.1   & 1.5  & 1.21 & 1.37 & 2.0  & 4.8  & 0.72 & $+$0.9 \\
0.5   & 0.9  & 0.91 & 0.93 & 2.8  & 1.4  & 0.72 & $-$0.1 \\
\bottomrule
\end{tabular*}
\caption{Forgetting and learning under a KL penalty toward the step-100 policy. Continuations start from the full step-100 state. KL: the penalty's own term (k3 estimate summed over each answer's tokens, divided by 2{,}048), mean over steps 281--300. Step 100 $\to$ 300: the two checks compared once per run, so a question that drops and comes back is not counted. Accuracy: change in points. Means over seeds.}
\label{tab:fence-sweep}
\end{table*}
\paragraph{Setup.}
We train Qwen3-0.6B-Base and Qwen3-1.7B-Base with Dr.~GRPO ($G=8$, $\beta=0$, 64 prompts per update) in verl~\citep{sheng2025hybridflow}, with verl's default AdamW settings (Appendix~\ref{app:expected_update}).
Every configuration is trained with five seeds.
The 0.6B model trains on MATH-lighteval Levels 1--3 (3,504 prompts) and the 1.7B model on all five levels (7,498).
The validation set holds 500 questions drawn from the test split uniformly across the training levels, after removing any question whose text appears in the training split.
Every 20 updates we save the weights and sample 32 answers to each validation question with vLLM~\citep{kwon2023efficient} (temperature 1, top-$p$ 1, 2,048-token limit).

\subsection{Forgetting at the default learning rate comes late and accumulates}
\label{subsec:exist_when}

\paragraph{Forgetting exists at the default learning rate.}
We train Qwen3-0.6B-Base and Qwen3-1.7B-Base for three learning rates $\eta$ ($5\times10^{-7}$, $10^{-6}$ and $3\times10^{-6}$) and report forgetting beyond chance (Section~\ref{sec:measurement}).
Results are summarized in Table~\ref{tab:unsolving} and Figure~\ref{fig:e1_u}b.
At verl's default rate, $\eta=10^{-6}$, we observe that forgetting exists for both model sizes.
For Qwen3-0.6B-Base, of the 303 questions (of 500) solved at $t^*$ in a run, 6.0 are forgotten by step 900, against a chance value of 0.64 (P-value $2\times10^{-19}$).
For Qwen3-1.7B-Base, of the 307 questions solved at $t^*$, 3.4 are forgotten, against a chance of 0.46 (P-value below $10^{-9}$).
Thus, 5.4 and 2.9 questions per run are forgotten beyond chance.
For all questions counted as forgotten in $\mathcal{F}(t^*,T)$, we checked their pass rates at the checkpoints $t^*-20$ and $T-20$, which were not used to measure the forgetting.
In all four settings where the forgetting count is above chance, the average pass rate of these questions dropped:  from 0.83 to 0.55 and 0.84 to 0.64 at $10^{-6}$, and from 0.69 to 0.47 and 0.76 to 0.51 at $3\times10^{-6}$ (0.6B and 1.7B, respectively). 

After $t^*$, the forgetting beyond chance per 20 steps on Qwen3-0.6B is 0.58 questions for $\eta=10^{-6}$ and 7.01 for $\eta=3\times10^{-6}$, more than ten times as much.\footnote{At $\eta=3\times10^{-6}$, two of the five Qwen3-0.6B runs enter a length runaway (at steps 390 and 688).
We read each up to its last check before it (steps 380 and 680).}
For Qwen3-1.7B, the forgetting beyond chance per 20 steps is 0.10 and 3.25.
The 0.10 per window is not detectable (P-value 0.11), but the count over the whole run, $|\mathcal{F}(t^*,T)|$, detects it (3.4 questions against a chance of 0.46).
At $\eta=5\times10^{-7}$, forgetting beyond chance is not detectable for either model (Table~\ref{tab:unsolving}).
This is consistent with Section~\ref{subsec:update_noise}: forgetting tracks the update noise, and the learning rate scales it.

\paragraph{Forgetting appears near the plateau.}
As a coarse marker of the plateau, we use $t^*$, the first checkpoint at which validation accuracy has made 95\% of its gain (dotted lines in Figure~\ref{fig:e1_u}a).
Before $t^*$, Table~\ref{tab:unsolving} shows a small excess on Qwen3-1.7B at $\eta=10^{-6}$ (0.59 questions per window against a chance of 0.53) and none in the other settings.
While questions are still being learned, many pass rates are rising, and for a rising question the chance is too high (Section~\ref{sec:measurement}).
A small amount of forgetting can therefore go undetected before $t^*$.
A stricter count that focuses on the questions solved at three checkpoints in a row removes most of this effect and gives the same reading (Appendix~\ref{app:plateau}).
We observe that forgetting starts growing after $t^*$ (Figure~\ref{fig:e1_u}b).
Figure~\ref{fig:e1_u}c compares every pair of model checkpoints of Qwen3-0.6B for $\eta=10^{-6}$.
When both checkpoints lie before $t^*$, forgetting is at or below chance on average.
When both lie after $t^*$, it is above chance.
Appendix~\ref{app:plateau} repeats the split before and after $t^*$ under three other definitions of the plateau.
In the settings with detectable forgetting (both models at $10^{-6}$ and $3\times10^{-6}$), it is first detected as accuracy makes the last 10\% of its gain (Appendix~\ref{app:plateau}).

\paragraph{Forgetting accumulates.}
For $\eta=10^{-6}$ the forgetting beyond chance is only 0.58 questions per 20-step window on Qwen3-0.6B, but it accumulates: the number of questions solved at $t^*$ and forgotten later grows with the time since $t^*$ (Figure~\ref{fig:e1_u}b).
On Qwen3-0.6B, by step 900 this forgetting costs about 0.3 points of accuracy per run (6.0 forgotten questions, losing 0.28 of their pass rate on average).
Gains on other questions hide this cost: accuracy still rises by about 2 points after $t^*$.
In the settings where forgetting is severe, this is visible in the accuracy curve.
For $\eta=3\times10^{-6}$, the 24.8 forgotten questions per run cost about 1.1 points (losing 0.22 of their pass rate on average), and accuracy falls after its peak (Figure~\ref{fig:e1_u}a): it is 64.4\% at $t^*$, 68.8\% at its peak (steps 120 to 260) and 64.3\% at the last checkpoint (on Qwen3-1.7B, 65.3\%, 69.1\% and 65.3\% respectively).
The accuracy curve therefore hides the forgetting at the default rate, while our metric of \textit{forgetting beyond chance} reveals it.

\begin{table*}[t]
\centering
\footnotesize
\setlength{\tabcolsep}{3pt}
\begin{tabular}{@{}llccccrc@{}}
\toprule
 & & Expected & Update-noise & Forgotten above & & Ratio to & Accuracy \\
Continuation & Change & update & variance & chance, per window & Difference & reference & change \\
\midrule
\multicolumn{8}{@{}l}{\emph{(a) Varying the update noise, at the reference's expected update}} \\
4$\times$ prompts & $P=256$ & 1 & $\tfrac14$ (0.19) & 1.32 & $-$6.15 [$-$8.86, $-$3.45] & 0.18 & $+$3.5 \\
Reference & $P=64$, $\eta=3\times10^{-6}$ & 1 & 1 & 7.47 & --- & 1 & $-$1.2 \\
Noise $\times$1.5 & advantage $\times(1\pm0.658)$ & 1 & 1.5 (1.48) & 10.32 & $+$2.85 [$-$0.68, 6.38] & 1.38 & $-$7.3 \\
Noise $\times$2$^{\ddagger}$ & advantage $\times(1\pm0.931)$ & 1 & 2 (2.25) & 14.76 & $+$7.17 [5.16, 9.18] & 1.98 & $-$12.3 \\
$\tfrac14$ prompts$^{\dagger}$ & $P=16$ & 1 & 4 (4.06) & 26.85 & $+$21.80 [8.75, 34.85] & 3.59 & $-$28.9 \\
\midrule
\multicolumn{8}{@{}l}{\emph{(b) Varying expected update, at the reference's update-noise variance}} \\
$\tfrac14$ prompts, half $\eta$$^{\S}$ & $P=16$, $\eta/2$ & $\tfrac12$ & 1 (1.03) & 11.57 & $+$4.10 [$-$7.33, 15.53] & 1.55 & $-$7.0 \\
Reference & $P=64$, $\eta=3\times10^{-6}$ & 1 & 1 & 7.47 & --- & 1 & $-$1.2 \\
4$\times$ prompts, $2\eta$ & $P=256$, $2\eta$ & 2 & 1 (0.97) & 5.64 & $-$1.83 [$-$4.76, 1.09] & 0.75 & $+$2.0 \\
\midrule
\multicolumn{8}{@{}l}{\emph{(c) Varying both}} \\
Half $\eta$ & $P=64$, $\eta/2$ & $\tfrac12$ & $\tfrac14$ (0.19) & 1.13 & $-$6.34 [$-$8.89, $-$3.80] & 0.15 & $+$1.8 \\
\bottomrule
\end{tabular}
\caption{Forgetting and learning in the continuations of Section~\ref{subsec:update_noise}. Expected update and update-noise variance are relative to the reference, by design, with the update-noise variance measured from the gradient norm in parentheses. Forgotten above chance: per 20-update window, pooled over the ten windows and the five seeds. Difference: from the reference, paired by seed, with its 95\,\% $t$-interval. Ratio to reference: forgotten above chance divided by the reference's. Accuracy change: over the 200 updates, in points, mean over seeds. $^{\dagger}$Three of the five seeds enter a length runaway (at updates 74, 147 and 171). $^{\ddagger}$One of the five seeds enters a length runaway (at update 179). Each is read up to its last check before the runaway. $^{\S}$In one of the five seeds the policy breaks for about five updates and then recovers (Appendix~\ref{app:breakdown}). Without that seed, forgotten above chance is 8.28 and the difference is $+0.06$ $[-3.08, 3.20]$.}
\label{tab:noise}
\end{table*}
\subsection{Reducing KL distance reduces forgetting at the cost of learning}
\label{subsec:kl_distance}
For forgetting across tasks, how far the policy moves from the base policy predicts how much it forgets~\cite{shenfeld2026rl}.
We test whether this holds for within-task forgetting.
Starting from the step-100 checkpoints of the Qwen3-0.6B-Base runs at $\eta=3\times10^{-6}$, past their $t^*$ (steps 20--40, Table~\ref{tab:unsolving}), we train seven continuations for 200 update steps.
The continuations differ only in a KL penalty $\beta\,\mathrm{KL}(\pi_\theta\,\|\,\pi_{\theta_{100}})$ that  keeps the policy close to the step-100 policy, with $\beta$ from 0 to 0.5. 

We observe that forgetting falls as the KL distance decreases, but much less than in proportion (Table~\ref{tab:fence-sweep}).
Every $\beta>0$ forgets less than $\beta=0$ (P-value at most $0.002$).
At $\beta=0.5$ the KL to the step-100 policy is about 37 times smaller than at $\beta=0$, but forgetting beyond chance is only 5.6 times smaller, falling from 5.13 to 0.91 questions per 20-step window.
Furthermore, introducing this KL penalty leads to reduced learning: the learned questions beyond chance fall from 5.39 to 0.93 per window, and at every $\beta$ about as many questions are learned as forgotten, so accuracy stays within a point, and no $\beta$ ends at an accuracy separated from $\beta=0$'s.
For every question the penalty keeps from being forgotten, it keeps about one from being learned.

We therefore conclude that keeping the policy close reduces forgetting, but the penalty does so by holding the policy still, so it limits learning too.
The KL distance does not explain forgetting beyond the fact that limiting movement limits forgetting.
To study forgetting at its source, Section~\ref{subsec:update_noise} separates each update into its expected update and its update noise, and asks which of the two causes forgetting.

\subsection{Forgetting is proportional to the update-noise variance}
\label{subsec:update_noise}

At each training step $t$, verl's default optimizer AdamW changes the policy weights by an update $\Delta\theta_t$ computed from the batch gradient $\hat g_t$.
We write $\hat g_t=\bar g_t+\xi_t$, where $\bar g_t$ is the expected gradient and $\xi_t$ is the gradient noise from sampling $P$ prompts and $G$ answers to each prompt.
AdamW divides the gradient by $\sqrt{v}$, where $v$ is its second moment.
We argue in Appendix~\ref{app:expected_update} that, for the analysis, we can drop momentum and weight decay and rewrite the update as follows:
\begin{equation}
\label{eq:update}
\Delta\theta_t=-\underbrace{\eta\,\frac{\bar g_t}{\sqrt{v}+\varepsilon}}_{\text{expected update}}\;-\;\underbrace{\eta\,\frac{\xi_t}{\sqrt{v}+\varepsilon}}_{\text{update noise}}.
\end{equation}
The expected update is the step the optimizer would take without gradient noise.
The update noise is the part of the step that the gradient noise adds.
If $v$ and $G$ are fixed, the expected update is proportional to $\eta$ and does not depend on $P$.
At the same weights, the update-noise variance then scales as $\eta^2/P$ (as shown in Appendix~\ref{app:expected_update}).

We ask whether the forgetting past $t^*$ can be understood at the level of a single update.
Specifically, does it depend on the expected update, on the update noise, or on both?
We change one term while keeping the other fixed and measure how the forgetting changes.
We start continuations like those of Section~\ref{subsec:kl_distance}.
Each continuation is run once per seed, from that seed's step-100 checkpoint (past $t^*$), for 200 updates.
For each seed, we estimate $v$ by computing gradients on 20 batches, each with 64 prompts, without moving the weights, and set $v$ to their mean square.
We then fix $v$ for the 200 updates.
Every continuation for the same seed uses the same fixed $v$, estimated at the step-100 weights, so the expected update and the update noise are in the same units in every continuation.
With a live $v$, each continuation's $v$ would follow its own gradient noise, and a change of $P$ would no longer change the update noise alone (Appendices~\ref{app:snr} and~\ref{app:noise_cut}).

\paragraph{Design.}
The reference continuation keeps the original run's batch ($P=64$ prompts, $G=8$ answers each) and learning rate.
It differs from the original run mainly in that $v$ is fixed.
Table~\ref{tab:noise} lists the other continuations, which differ from the reference in three ways:
\begin{enumerate}
\item \emph{Varying the update noise, while keeping the reference's expected update} (Table~\ref{tab:noise}(a)).
Four times the prompts ($P=256$) divides the update-noise variance by four, and a quarter of the prompts ($P=16$) multiplies it by four.
Two more continuations change the update noise without changing the prompts (Noise $\times1.5$ and Noise $\times2$).
They keep the reference's batch and multiply each answer's advantage by $1+\delta$ or $1-\delta$, with the sign drawn at random for each answer.
The factor has mean one, so the expected update is unchanged.
By design, the update-noise variance grows 1.5 and 2 times, for $\delta=0.658$ and $0.931$ (Appendix~\ref{app:kappa}).
\item \emph{Varying the expected update, while keeping the reference's update noise} (Table~\ref{tab:noise}(b)).
Halving $\eta$ halves the expected update, but it also divides the update-noise variance by four.
So we also divide $P$ by four ($P=16$), and the update-noise variance returns to the reference's.
In the same way, $2\eta$ with $P=256$ doubles the expected update at the reference's update-noise variance.
\item \emph{Varying both} (Table~\ref{tab:noise}(c)).
Half $\eta$ with $P=64$ is a plain learning-rate cut.
It halves the expected update and divides the update-noise variance by four.
This gives it the update-noise variance of \cont{$4\times$ prompts} at half the expected update, so the two can be compared.
\end{enumerate}
The update-noise variances are the designed values.
We also measure each continuation's update-noise variance from the logged gradient norms (Appendix~\ref{app:measured_noise}), and Table~\ref{tab:noise} gives the measured values in parentheses.

\paragraph{At the same expected update, the update noise sets the forgetting.}
At the reference's expected update, the forgetting grows with the update-noise variance measured from the gradient norm, nearly in proportion (Table~\ref{tab:noise}(a)).
At 0.19 times the reference's measured update-noise variance (\cont{$4\times$ prompts}), a continuation forgets 0.18 times as much (1.32 questions per window against 7.47).
At 4.06 times (\cont{$\tfrac14$ prompts}), it forgets 3.59 times as much (26.85).

The \cont{$4\times$ prompts} and \cont{$\tfrac14$ prompts} continuations change the number of prompts together with the update noise.
The two Noise continuations (\cont{Noise $\times1.5$} and \cont{Noise $\times2$}) change the update noise alone and keep the reference's prompts, batch and expected update.
With the prompts unchanged, the forgetting still rises with the update noise.
\cont{Noise $\times1.5$} forgets 2.85 more questions per window than the reference, but the 95\,\% interval of this difference includes zero ($[-0.68, 6.38]$).
\cont{Noise $\times2$} forgets 7.17 more ($[5.16, 9.18]$), and it also forgets more than \cont{Noise $\times1.5$} ($+4.32$ $[0.81, 7.82]$).

We therefore conclude that the update noise, not the number of prompts, sets the forgetting.\footnote{Almost all of each step is update noise (Appendix~\ref{app:snr}), so the size of each step also comes from the update noise.
We do not test a step of the same size without update noise.}
Less update noise also raises accuracy.
With \cont{$4\times$ prompts}, validation accuracy rises by 3.5 points over the 200 updates, while the reference's falls by 1.2 (paired difference $+4.8$ $[3.0, 6.5]$).

\paragraph{At the same update-noise variance, the expected update has no detectable effect on the forgetting.}
Table~\ref{tab:noise}(b) keeps the reference's update-noise variance and changes the expected update.
Doubling the expected update (\cont{$4\times$ prompts, $2\eta$}) gives 5.64 questions per window against the reference's 7.47 ($-1.83$ $[-4.76, 1.09]$).
Halving it (\cont{$\tfrac14$ prompts, half $\eta$}) gives 11.57 ($+4.10$ $[-7.33, 15.53]$), but the excess over the reference comes from one seed, in which the policy breaks for about five updates and then recovers (Appendix~\ref{app:breakdown}).
Without that seed the difference between \cont{$\tfrac14$ prompts, half $\eta$} and the reference is $+0.06$ $[-3.08, 3.20]$, and the difference between \cont{$4\times$ prompts, $2\eta$} and the reference is $-2.66$ $[-5.35, 0.03]$ (Table~\ref{tab:noise_four}).
With all five seeds, the difference between \cont{$4\times$ prompts, $2\eta$} and \cont{$\tfrac14$ prompts, half $\eta$} is $-5.94$ $[-15.1, 3.2]$.
All of these intervals include zero, so these differences are within the variation between seeds.
The same holds for \cont{Half $\eta$} and \cont{$4\times$ prompts}, which have the same update-noise variance.
\cont{Half $\eta$} has half the expected update, and the two forget about the same ($-0.19$ $[-0.69, 0.31]$).

Thus, we conclude that past $t^*$ the update noise sets how much is forgotten, nearly in proportion to its variance.
Furthermore, we detect no consistent effect of the expected update on the forgetting.
However, the expected update matters for learning, and we discuss this further in Section~\ref{subsec:design_principle} when we propose the AGN method.
We also give a regression fit of Table~\ref{tab:noise} in Appendix~\ref{app:fits}.

\section{Reducing Within-Task Forgetting}
\label{sec:method}

\subsection{Design principles}
\label{subsec:design_principle}
Section~\ref{subsec:update_noise} found that past $t^*$ the forgetting follows the update-noise variance (exponent 0.98 $[0.85, 1.10]$, Appendix~\ref{app:fits}).
The expected update (Equation~\eqref{eq:update}) carries the learning signal and should be kept.
A method that reduces the forgetting should follow three principles: when to act, what to keep and what to change.

\paragraph{When to act: from the plateau onwards.}
Little forgetting is detected before $t^*$, and most of it comes after (Section~\ref{subsec:exist_when}).
A method that switches on near $t^*$ would address most of the forgetting while leaving the early learning unchanged.
Since $t^*$ is defined from the final accuracy, the plateau needs to be estimated during training (Section~\ref{subsec:agn}).

\paragraph{What to keep: the expected update.}
Accuracy changes little after the plateau, but questions are still being learned.
In each 20-step window after the estimated plateau, the unchanged run learns about as many questions as it forgets (5.16 against 5.56 under Dr.~GRPO, 6.26 against 6.65 under PPO and 6.85 against 5.56 under DAPO, Qwen3-0.6B-Base, last column of Table~\ref{tab:agn_results}).
At the same update-noise variance, a larger expected update gives more learning.
This is illustrated in Table~\ref{tab:noise} of Section~\ref{subsec:update_noise}.
At a quarter of the reference's update-noise variance, both \cont{Half $\eta$} and \cont{$4\times$ prompts} continuations forget about the same (1.13 against 1.32 questions per window).
But \cont{$4\times$ prompts} has twice the expected update, and it gains $+1.6$ $[0.8, 2.4]$ points more in validation accuracy over the 200 updates.
At the reference's update-noise variance, \cont{$4\times$ prompts, $2\eta$} also has twice the expected update of the reference.
It gains 2.0 points while the reference loses 1.2 (paired difference $+3.3$ $[1.3, 5.3]$).
A method should therefore keep the expected update of the unchanged run.

\paragraph{What to change: the update noise, at the same compute.}
The method should lower the update noise to reduce forgetting.
The update noise can be cut by increasing the number of prompts $P$, by increasing the number of answers per prompt $G$, or simply by reducing the learning rate $\eta$ (Appendix~\ref{app:expected_update} or \citealp{smith2017don, zhang2026beyond}).
A learning-rate cut would also cut the expected update and reduce the learning after the plateau.
Increasing $P$ or $G$ would lower the update noise without shrinking the expected update, but only with proportionally more answers.
However, the same number of answers can be allocated dynamically across the prompts.
Under Dr.~GRPO every answer of a decided prompt has zero advantage, so the prompt adds nothing to the update.
After the plateau, 50 to 67\,\% of the prompts in a batch are decided (step 200 of the unchanged run, Section~\ref{subsec:agn_results}).
Moving their answers to the undecided prompts keeps the total number of answers the same.
Each undecided prompt's contribution to the update is then estimated from more answers and has less gradient noise (Appendix~\ref{app:energy}).

\subsection{Adaptive Group Number}
\label{subsec:agn}

\begin{algorithm}[!t]
\caption{Dr.~GRPO with AGN at a fixed budget of $B = PG$ answers per update. Each pass of the loop is one update. Blue marks what AGN adds: the switch step $\tau$, the group sizes $G_q$ with their weight, and the second moment $\hat v^{\mathrm{base}}_t$. Constants are in Section~\ref{subsec:agn}.}
\label{alg:agn}
\renewcommand{\algorithmicrequire}{\textbf{Input:}}
\footnotesize
\begin{algorithmic}[1]
\REQUIRE initial weights $\theta_1$ of the policy $\pi_\theta$, training prompts, reward $R$, number of updates $T$, prompts per update $P$, group size $G$, learning rate $\eta$, AdamW rates $\beta_1$ and $\beta_2$\new{, screen size $s$, window $w$, threshold $\rho$, smoothing weight $\alpha$}
\STATE $m_0\gets 0$,\ \ $v_0\gets 0$,\ \ \new{$E^{\mathrm{AGN}}_0\gets 0$}, \ \ \new{$E^{\mathrm{base}}_0\gets 0$},\ \ \new{$\tau\gets\infty$}
\FOR{$t=1$ {\bfseries to} $T$}
\STATE Draw $P$ training prompts and set $\theta_{\mathrm{old}}\gets\theta_t$
\IF{$t\le\tau$}
\STATE $\forall$ prompt $\mathbf{q}$: $G_q\gets G$, and $\forall$ answer $i\le G$: sample $\mathbf{o}_{q,i}\sim\pi_{\theta_{\mathrm{old}}}(\cdot\mid\mathbf{q})$
\ELSE
\STATE \new{Screen: $\forall$ prompt $\mathbf{q}$, $\forall$ answer $i\le s$: sample $\mathbf{o}_{q,i}$}
\STATE \new{$\mathcal{D}\gets$ the prompts whose $s$ answers agree, $\mathcal{U}\gets$ the other prompts}
\STATE \new{$\forall$ prompt $\mathbf{q}\in\mathcal{D}$: $G_q\gets s$;\ \ $\forall$ prompt $\mathbf{q}\in\mathcal{U}$: $G_q\gets G+\big\lfloor (G-s)\,\lvert\mathcal{D}\rvert/\lvert\mathcal{U}\rvert\big\rfloor$}
\STATE \new{$\forall$ prompt $\mathbf{q}\in\mathcal{U}$, $\forall$ answer $s<i\le G_q$: sample $\mathbf{o}_{q,i}$}
\ENDIF
\STATE $\hat A_{q,i}\gets\new{\frac{G-1}{G_q-1}}\big(R(\mathbf{q},\mathbf{o}_{q,i})-\overline{R}_{\mathbf q}\big)$\\
\hspace*{3.2em}$\forall$ prompt $\mathbf{q}$, $\forall$ answer $i\le G_q$
\STATE $\mathcal{J}_{\mathbf{q}}(\theta)\gets\frac{1}{G}\sum_{i=1}^{\new{G_q}}\sum_{k=1}^{|\mathbf{o}_{q,i}|}\min\!\big[\,r_{q,i,k}(\theta)\,\hat A_{q,i},$\\
\hspace*{3.2em}$\operatorname{clip}\big(r_{q,i,k}(\theta),\,1-\epsilon,\,1+\epsilon\big)\,\hat A_{q,i}\big]$\ \ $\forall$ prompt $\mathbf{q}$
\STATE $\hat g_t\gets-\nabla_\theta\,\frac{1}{P}\sum_{\mathbf{q}}\mathcal{J}_{\mathbf{q}}(\theta)$ at $\theta=\theta_t$
\STATE $m_t\gets\beta_1 m_{t-1}+(1-\beta_1)\,\hat g_t$,\ \ $\hat m_t\gets m_t/(1-\beta_1^{\,t})$
\STATE $v_t\gets\beta_2 v_{t-1}+(1-\beta_2)\,\hat g_t^{\,2}$,\ \ $\hat v_t\gets v_t/(1-\beta_2^{\,t})$
\STATE \new{$S^{\mathrm{AGN}}_t\gets\sum_{q}\sum_{i\le G_q}\hat A_{q,i}^{2}$}
\STATE \new{$\hat S^{\mathrm{base}}_t\gets\sum_{q}\sum_{i\le G}\big(R(\mathbf{q},\mathbf{o}_{q,i})-\overline{R}_{\mathbf q}\big)^{2}$ if $t\le\tau$, else}\\
\hspace*{3.2em}\new{$\frac{G-1}{s-1}\sum_{q}\sum_{i\le s}\big(R(\mathbf{q},\mathbf{o}_{q,i})-\overline{R}^{\,s}_{\mathbf q}\big)^{2}$}
\STATE \new{$E^{\mathrm{AGN}}_t\gets\beta_2 E^{\mathrm{AGN}}_{t-1}+(1-\beta_2)\,S^{\mathrm{AGN}}_t$}
\STATE \new{$E^{\mathrm{base}}_t\gets\beta_2 E^{\mathrm{base}}_{t-1}+(1-\beta_2)\,\hat S^{\mathrm{base}}_t$}
\STATE \new{$\hat v^{\mathrm{base}}_t\gets\hat v_t\,E^{\mathrm{base}}_t\big/E^{\mathrm{AGN}}_t$}
\STATE $\theta_{t+1}\gets\theta_t-\eta\,\hat m_t\big/\sqrt{\new{\hat v^{\mathrm{base}}_t}}$
\STATE \new{$H_t\gets$ mean per-token entropy of the update's answers,\ \ $\bar H_t\gets(1-\alpha)\,\bar H_{t-1}+\alpha H_t$}
\IF{\new{$\tau=\infty$ and $t>w$ and $\bar H_{t-w}-\bar H_t<\rho\,(H_0-\bar H_t)$}}
\STATE \new{$\tau\gets t$} \COMMENT{\new{AGN acts from update $t+1$}}
\ENDIF
\ENDFOR
\end{algorithmic}
\vspace{2pt}
\par\noindent\begin{minipage}{\linewidth}\scriptsize
$P$ prompts per update, $G$ the base algorithm's group size and $s$ the screen.
$\mathcal{D}$ and $\mathcal{U}$ are the decided and undecided prompts of the update, and $\sum_q G_q\le PG$.
$\hat A^{\mathrm{base}}_{q,i}$ are Dr.~GRPO's advantages on the first $G$ answers of every prompt.
$H_t$ is the per-token entropy of the update's answers, $\bar H_t$ its EMA with weight $\alpha$, and $H_0$ the mean of $H_1$ to $H_3$.
$\hat m_t$ and $\hat v_t$ are AdamW's bias-corrected moments of AGN's gradient (AdamW's $\varepsilon$ omitted), and $E_t$ uses AdamW's $\beta_2$. $\hat v^{\mathrm{base}}_t$ estimates the second moment that Dr.~GRPO's gradient would have. Up to the scalar proxy $S_t$, the step is the one Dr.~GRPO's
AdamW would take on AGN's gradient (Section~\ref{subsec:agn}).
$\mathbf{o}_{q,i}$, $i=1,\ldots,G_q$, are the answers of prompt $\mathbf{q}$ in the order sampled.
$\overline{R}_{\mathbf q}$ is the mean reward of the $G_q$ answers of prompt $\mathbf{q}$, and $\overline{R}^{\,s}_{\mathbf q}$ that of its $s$ screen answers.
$r_{q,i,k}$ is the token ratio of Equation~\eqref{eq:grpo} at token $k$ of answer $\mathbf{o}_{q,i}$, and $\epsilon$ the clipping threshold.
Decided prompts have zero advantages, so $S^{\mathrm{AGN}}_t$ is the sum over $\mathcal{U}$ of Equation~\eqref{eq:sums}.
Up to step $\new{\tau}$: $G_q=G$ and $\hat v^{\mathrm{base}}_t=\hat v_t$, i.e.\ Dr.~GRPO.
\end{minipage}
\end{algorithm}

We propose Adaptive Group Number (AGN), which follows the three principles of Section~\ref{subsec:design_principle}.
AGN leaves the base algorithm unchanged until it estimates the plateau from the policy's entropy, and then switches on.
It reduces within-task forgetting (Table~\ref{tab:agn_results}).
This section gives AGN's specification for Dr.~GRPO (Algorithm~\ref{alg:agn}).

\paragraph{Plateau detection.}
\citet{cui2025entropy} find that RLVR trades entropy for reward, $R = -a\,e^{H} + b$, and the reward stops rising when the entropy stops falling.
AGN uses this finding to estimate the plateau from the policy's entropy.
Let $H_t$ be the mean per-token entropy of the update's answers, which the trainer already computes in the update's forward pass.
AGN smooths it, $\bar H_t = (1-\alpha)\bar H_{t-1} + \alpha H_t$, takes $H_0$ as the mean of the first three steps, and switches on at the first step $\tau > w$ at which
\begin{equation}
  \bar H_{\tau - w} - \bar H_\tau < \rho\,\bigl(H_0 - \bar H_\tau\bigr).
  \label{eq:trigger}
\end{equation}
In words, the entropy drop over the last $w$ steps is less than $\rho$ times the total drop since the start.
We use $\rho = 0.05$, which mirrors the 95\,\% in the definition of $t^*$.
The window $w = 20$ is the spacing of our validation checks, and the smoothing $\alpha = 0.1$ was chosen in advance.
None of $\rho$, $w$ and $\alpha$ was tuned, and all three are the same in every setting.
Once Equation~\eqref{eq:trigger} is satisfied, AGN acts from the next update and stays on.

\paragraph{Answer reallocation and advantage weight.}
After the switch, each update keeps the base algorithm's budget of $B = P\times G$ answers for its $P$ prompts, where $G$ is the number of answers the base algorithm samples per prompt ($P = 64$, and $G = 8$ as in Dr.~GRPO~\citep{liu2025understanding}).
AGN samples these answers in two rounds.
In the first round every prompt gets $s = 4$ answers.
We call this round the \emph{screen}, because it checks which prompts are decided.
A prompt whose $s$ answers all agree, all right or all wrong, is treated as decided.
No further answers are sampled for it, and its $G - s$ unused answers go to a shared pool.
In the second round the undecided prompts split the pool equally, so each undecided prompt $q$ gets
\begin{equation}
  G_q =  G + \left\lfloor \frac{(G - s)\,\lvert\mathcal{D}\rvert}{\lvert\mathcal{U}\rvert} \right\rfloor
  \label{eq:gq}
\end{equation}
answers in total, where $\mathcal{D}$ and $\mathcal{U}$ are the sets of decided and undecided prompts.
An update under AGN never uses more than the base algorithm's $B$ answers.
For implementation simplicity in verl, our code uses a lazy implementation that generates additional answers to emulate AGN's two rounds.
AGN's two-round sampler can produce the same distribution of updates with fewer generated answers under the conditions detailed in Appendix~\ref{app:agn_lazy}.

After the reallocation, each undecided prompt's advantages are multiplied by $(G-1)/(G_q-1)$.
Under Dr.~GRPO, the advantages of $n$ answers give a prompt an expected contribution proportional to $n-1$, so the weight brings $G_q$ answers back to the expected contribution of $G$.
The prompt's gradient-noise variance falls by the same factor, $(G-1)/(G_q-1)$ (Appendix~\ref{app:energy}).
The screen loses part of the expected update.
A prompt whose first $s$ answers all agree gets no gradient, even if its $G$ answers would have been mixed.
At about 20 answers per undecided prompt, AGN keeps 88\,\% of the expected update of a prompt solved half the time and 52\,\% of one solved once in 8 (Appendix~\ref{app:energy}).
Even with this loss, AGN's whole update keeps more of the expected update than a learning-rate cut with the same update-noise variance at step 200, in all three Dr.~GRPO settings (Figure~\ref{fig:agn_direction}).

\begin{figure*}[!t]
 \centering
 \includegraphics[width=\textwidth]{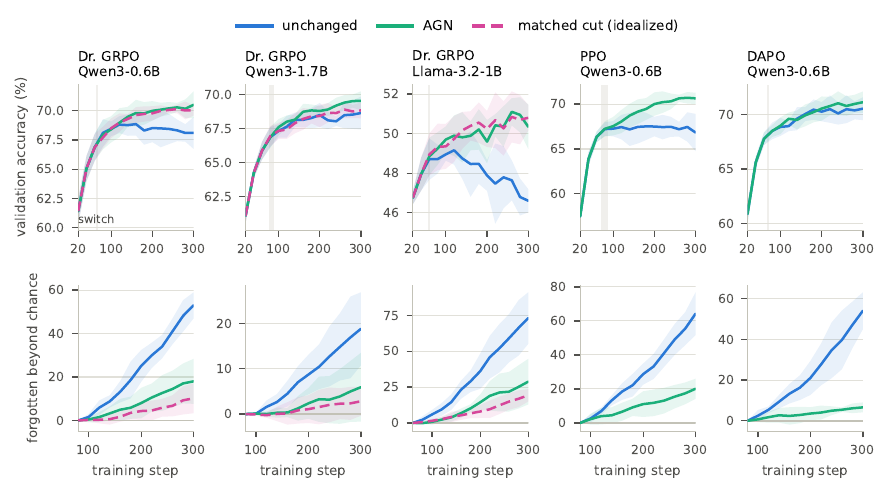}
 \caption{AGN against the unchanged run in the five settings (mean of five seeds with 95\,\% $t$-bands).
Top: validation accuracy, with the steps at which the detector fired shaded.
Bottom: questions forgotten beyond chance, summed over the 20-step windows after the switch.
The dashed line is the matched cut, the learning-rate cut that follows the ratio $b_t$ that AGN logs, run under Dr.~GRPO only (Appendix~\ref{app:matched_cut}). It is idealized because it requires AGN's run to finish first.}
 \label{fig:agn_curves}
\end{figure*}

\begin{table*}[t]
\caption{AGN against the unchanged run at step 300, in five settings (Llama-3.2-1B is the instruct model). Each value is the mean over five seeds. Differences (AGN $-$ unchanged) are paired by seed, with their 95\,\% $t$-interval in brackets, and the mean is in bold where the interval excludes zero. The middle columns count the questions forgotten beyond chance per 20-step window after the switch, pooled over the seeds' windows. The last column gives the unchanged run's learned and forgotten questions per window after the switch.}
\label{tab:agn_results}
\vskip 0.1in
\centering
\footnotesize
\setlength{\tabcolsep}{3.5pt}
\begin{tabular}{@{}llccccccc@{}}
\toprule
 & & \multicolumn{3}{c}{Validation accuracy (\%)} & \multicolumn{3}{c}{Forgotten beyond chance} & Unchanged run \\
\cmidrule(lr){3-5}\cmidrule(lr){6-8}\cmidrule(l){9-9}
Algorithm & Model & Unchanged & AGN & Difference & Unchanged & AGN & Difference & learned / forgotten \\
\midrule
Dr.~GRPO & Qwen3-0.6B & 68.10 & 70.51 & $\mathbf{+2.41}$ [$+0.61$, $+4.21$] & 4.82 & 1.64 & $\mathbf{-3.18}$ [$-4.59$, $-1.77$] & 5.16 / 5.56 \\
 & Qwen3-1.7B & 68.63 & 69.53 & $+0.89$ [$-0.25$, $+2.03$] & 1.85 & 0.58 & $\mathbf{-1.27}$ [$-1.90$, $-0.64$] & 2.65 / 2.35 \\
 & Llama-3.2-1B & 46.60 & 50.35 & $\mathbf{+3.74}$ [$+3.00$, $+4.48$] & 6.19 & 2.44 & $\mathbf{-3.75}$ [$-4.37$, $-3.13$] & 6.53 / 6.83 \\
\addlinespace
PPO & Qwen3-0.6B & 66.83 & 70.64 & $\mathbf{+3.81}$ [$+1.92$, $+5.70$] & 5.95 & 1.86 & $\mathbf{-4.07}$ [$-5.24$, $-2.89$] & 6.26 / 6.65 \\
DAPO & Qwen3-0.6B & 70.53 & 71.12 & $+0.59$ [$-0.97$, $+2.15$] & 4.91 & 0.60 & $\mathbf{-4.31}$ [$-5.10$, $-3.53$] & 6.85 / 5.56 \\
\bottomrule
\end{tabular}
\end{table*}

\paragraph{Second-moment correction.}
Left alone, AdamW would scale AGN's update noise back up.
AdamW divides every step by $\sqrt{\hat v_t}$, where $\hat v_t$ is its moving average of the squared gradient (Equation~\eqref{eq:update}).
After the plateau the gradient is largely noise (Appendix~\ref{app:snr}), so this divisor is about the size of the gradient noise.
AGN's gradient has less gradient noise than the base algorithm's, so its divisor shrinks, and a smaller divisor makes both parts of the step larger.
The update noise grows back to the base algorithm's level.
The expected update, which AGN did not cut, grows by the same factor and ends up larger than the base algorithm's (Appendix~\ref{app:noise_cut}).
AdamW therefore needs a second moment that treats AGN's gradient as if it had the base algorithm's gradient noise.
AGN estimates such a second moment, $\hat v_t^{\mathrm{base}}$, and uses it as the second moment in the optimizer step.
The update noise then keeps AGN's cut, and the expected update is not enlarged.

The estimate does not need the base algorithm's gradient.
Each answer contributes to the gradient in proportion to its advantage, so the gradient-noise variance scales with the sum of squared advantages (Appendix~\ref{app:energy}).
We define two such sums at every update, $S_t^{\mathrm{AGN}}$ for AGN's gradient and $S_t^{\mathrm{base}}$ for the gradient the base algorithm would have had on the same prompts:
\begin{equation}
  S_t^{\mathrm{AGN}} = \sum_{q \in \mathcal{U}} \sum_{i=1}^{G_q} \hat A_{q,i}^2,
  \qquad
  S_t^{\mathrm{base}} = \sum_{q=1}^{P} \sum_{i=1}^{G} \bigl(\hat A^{\mathrm{base}}_{q,i}\bigr)^2.
  \label{eq:sums}
\end{equation}
Here $\hat A_{q,i}$ are AGN's weighted advantges and $\hat A^{\mathrm{base}}_{q,i}$ are those the base algorithm would give the first $G$ answers of every prompt.
After the switch, we use the estimate of $S_t^{\mathrm{base}}$ from the $s$ screening answers (Algorithm~\ref{alg:agn}) in the ratio and moving average below.
The ratio $b_t = S_t^{\mathrm{AGN}}/S_t^{\mathrm{base}}$ says how much less gradient noise AGN has than the base algorithm. 
AGN averages each sum using AdamW's rate $\beta_2$, such that $E_t^{\mathrm{base}} = \beta_2 E_{t-1}^{\mathrm{base}} + (1-\beta_2) S_t^{\mathrm{base}}$ and $E_t^{\mathrm{AGN}} = \beta_2 E_{t-1}^{\mathrm{AGN}} + (1-\beta_2) S_t^{\mathrm{AGN}}$.
This makes both tracking sums move as slowly as $\hat v_t$ does.
AGN then sets
\begin{equation}
  \hat v_t^{\mathrm{base}} = \hat v_t\,\frac{E_t^{\mathrm{base}}}{E_t^{\mathrm{AGN}}}.
  \label{eq:vbase}
\end{equation}
In our runs $\hat v_t$ had fallen to about 0.47 of $\hat v_t^{\mathrm{base}}$ by step 300 (Qwen3-0.6B and 1.7B, Dr.~GRPO).

\paragraph{PPO and DAPO.}
The detector, the answer reallocation and the second-moment correction carry over to PPO and DAPO with the same constants, and each algorithm runs unchanged before the switch.
Under PPO a decided prompt still has non-zero advantages, so AGN drops it from the actor's loss.
An undecided prompt's advantages are weighted by $G/G_q$.
Under DAPO the answer reallocation replaces dynamic sampling after the switch, so no new prompts are drawn.
Appendix~\ref{app:ppo_dapo} gives the details and both algorithms (Algorithms~\ref{alg:agn-ppo} and~\ref{alg:agn-dapo}).

\subsection{Experiments}
\label{subsec:agn_results}
\paragraph{Setup.}
We test AGN under three base algorithms and on three models.
Under Dr.~GRPO we train Qwen3-0.6B-Base and Llama-3.2-1B-Instruct~\citep{grattafiori2024llama} on MATH-lighteval~\cite{hendrycksmath2021} Levels 1--3 and Qwen3-1.7B-Base on MATH-lighteval Levels 1--5.
Under PPO and DAPO we train Qwen3-0.6B-Base on MATH-lighteval Levels 1--3.
Every run uses $\eta = 3\times10^{-6}$, $P = 64$ prompts and $G = 8$ answers per prompt, no KL term and 300 updates.
Each setting has five seeds.

Each run first trains with the base algorithm until the detector of Section~\ref{subsec:agn} fires at step $\tau$, and its full state at $\tau$ is saved.
From there onwards, the unchanged run continues the base algorithm and AGN switches on at step $\tau+1$.
Under Dr.~GRPO, a third run called the \emph{matched cut} (Appendix~\ref{app:matched_cut}) cuts the learning rate from $\tau + 1$ onwards to follow the ratio $b_t$ that AGN logs.
The matched cut is idealized because it requires AGN's run to finish first.
We compare the runs by their differences paired by seed and report the mean with its 95\,\% $t$-interval over the five seeds. 

We measure validation accuracy every 20 updates on the  validation set (Section~\ref{sec:finding}).
Within-task forgetting is counted as in Section~\ref{sec:measurement}, in each 20-step window after the switch.

\paragraph{Accuracy.}
Averaged over five seeds, AGN ends with higher validation accuracy than the unchanged run in all five settings (Table~\ref{tab:agn_results}, Figure~\ref{fig:agn_curves}).
The gain at step 300 is $+2.41$ points for Qwen3-0.6B with Dr.~GRPO ([$0.61, 4.21$]), $+3.81$ for Qwen3-0.6B with PPO ([$1.92, 5.70$]) and $+3.74$ for Dr.~GRPO with Llama-3.2-1B-Instruct ([$3.00, 4.48$]).
For Qwen3-1.7B with Dr.~GRPO ($+0.89$ [$-0.25$, 2.03]) and for Qwen3-0.6B with DAPO ($+0.59$ [$-0.97$, 2.15]), AGN's accuracy is not separated from the unchanged run's.
These are the two settings where the unchanged run still learns more questions than it forgets after the switch.
In the other three settings, forgetting is stronger than learning after the plateau, and thus the accuracy stalls or falls. 
Under DAPO, AGN generates about a quarter of the answers that DAPO generates after the switch (512 answers per update under AGN against about 2,050 under DAPO).

\begin{figure}[t]
 \centering
 \includegraphics[width=\linewidth]{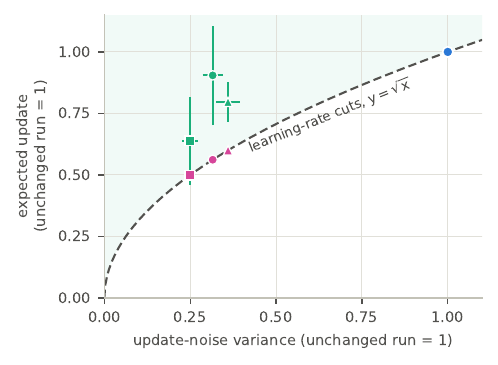}
\caption{AGN against learning-rate cuts, for single updates at the unchanged run's weights at step 200 (Adam's metric, without the token embedding).
A cut by $c$ has update-noise variance $c^2$ and expected update $c$, so every cut lies on the dashed curve.
Green: AGN on Qwen3-0.6B (circle), Qwen3-1.7B (square) and Llama-3.2-1B-Instruct (triangle), with 95\,\% $t$-intervals over five seeds.
Pink: the cut with AGN's update-noise variance, computed from this rule.
Blue: the unchanged run.
Both axes were defined after the measurement.}
 \label{fig:agn_direction}
\end{figure}

\paragraph{Forgetting.}
Both AGN and the matched cut lower the forgetting.
After the switch, AGN shows smaller \textit{forgetting beyond chance} than the unchanged run in all five settings (Table~\ref{tab:agn_results}, bottom row of Figure~\ref{fig:agn_curves}).
It shows only 34\% of the forgetting of the unchanged run for Qwen3-0.6B with Dr.~GRPO, 31\% for Qwen3-1.7B, 39\% for Llama-3.2-1B-Instruct, 31\% for PPO and 12\% for DAPO.
Under Dr.~GRPO, AGN's update-noise variance is 28\,\%, 24\,\% and 35\,\% of the base algorithm's on the same prompts (Qwen3-0.6B, Qwen3-1.7B and Llama-3.2-1B-Instruct).
This is the ratio $S_t^{\mathrm{AGN}}/S_t^{\mathrm{base}}$ of Equation~\eqref{eq:sums}, averaged over the updates after the switch, and a direct measurement at step 200 gives similar values (Figure~\ref{fig:agn_direction}).
In each setting AGN's share of the forgetting is slightly above its ratio $b_t$.
Under Dr.~GRPO, the matched cut lowers the forgetting too, to 19\,\%, 15\,\% and 26\,\% of the unchanged run's (Qwen3-0.6B, Qwen3-1.7B and Llama-3.2-1B-Instruct). 
At the same update-noise variance by the ratio $b_t$, AGN forgets more than the matched cut in the mean, but none of the differences is separated ($+0.71$ $[-0.48, +1.90]$, $+0.32$ $[-0.50, +1.13]$ and $+0.79$ $[-0.43, +2.02]$ questions per window).

\begin{table}[t]
\caption{AGN minus the matched cut, at the same update-noise variance by the ratio $b_t$ (mean and 95\,\% $t$-interval over five seeds).
Bold: the interval excludes zero.
The count of learned questions was defined after the first results (Table~\ref{tab:learned_by_300}).}
\label{tab:agn_vs_cut}
\centering
\small
\setlength{\tabcolsep}{5pt}
\begin{tabular}{@{}lccc@{}}
\toprule
 & Qwen3-0.6B & Qwen3-1.7B & Llama-3.2-1B \\
\midrule
Forgetting & $+0.71$ & $+0.32$ & $+0.79$ \\
{\scriptsize per window} & {\scriptsize $[-0.48, +1.90]$} & {\scriptsize $[-0.50, +1.13]$} & {\scriptsize $[-0.43, +2.02]$} \\
\addlinespace
Accuracy & $+0.49$ & $+0.70$ & $-0.45$ \\
{\scriptsize points, step 300} & {\scriptsize $[-0.99, +1.97]$} & {\scriptsize $[-0.40, +1.81]$} & {\scriptsize $[-1.68, +0.77]$} \\
\addlinespace
Learned & $\mathbf{+5.40}$ & $\mathbf{+5.40}$ & $-2.36$ \\
{\scriptsize by step 300} & {\scriptsize $\mathbf{[+1.41, +9.38]}$} & {\scriptsize $\mathbf{[+0.58, +10.22]}$} & {\scriptsize $[-9.63, +4.90]$} \\
\bottomrule
\end{tabular}
\end{table}

\paragraph{AGN vs. matched learning-rate cut.}
At the same update-noise variance by the ratio $b_t$, AGN is not separated from the matched cut in forgetting, in accuracy or in the questions learned, with two exceptions (Table~\ref{tab:agn_vs_cut}).
On Qwen3-0.6B and Qwen3-1.7B, AGN learned 5.40 $[1.41, 9.38]$ and 5.40 $[0.58, 10.22]$ more questions than the matched cut by step 300.
However,  AGN does differ from the matched learning-rate cut in the direction of its update.
For the same 64 prompts at the unchanged run's weights at step 200, we computed AGN's update, the base algorithm's update and an estimate of the base algorithm's expected update from 32 further answers to each prompt.
AGN's update had the higher cosine similarity with this estimate in all three settings (by 0.017 $[0.008, 0.026]$, 0.012 $[0.001, 0.023]$ and 0.015 $[0.005, 0.025]$).
A learning-rate cut scales an update without changing its direction, so its cosine similarity is the base algorithm's.
As shown in Figure~\ref{fig:agn_direction}, AGN keeps more of the expected update than the cut with the same update-noise variance at step 200 on Qwen3-0.6B (by 0.343 $[0.164, 0.522]$ of the unchanged run's expected update) and on Llama-3.2-1B-Instruct (by 0.197 $[0.134, 0.260]$).
On Qwen3-1.7B the difference is not separated (0.140 $[-0.035, 0.316]$).

\paragraph{The switch and $t^*$.}
The detector fired in all 25 runs, between steps 57 and 89, with constants fixed before any of these runs and shared by all settings (Table~\ref{tab:detector}).
The $t^*$ of the unchanged run is known only after training, and it ranges from step 20 to step 180.
On average the detector fired 30 steps away from $t^*$.
It fired after $t^*$ in 17 runs, by 2 to 41 steps, and before $t^*$ in 8 runs, by 13 to 91 steps.
By setting, the detector fired on average 4 steps before $t^*$ under Dr.~GRPO on Qwen3-0.6B, 29 steps before on Qwen3-1.7B, 39 steps after on Llama-3.2-1B-Instruct, 25 steps after under PPO and 31 steps before under DAPO.

\section{Limitations}
\label{sec:limitations}

\paragraph{Scale and scope.}
We note that all models used in this paper are considered small, as we used Qwen3-0.6B-Base, Qwen3-1.7B-Base and Llama-3.2-1B-Instruct.
Furthermore, we only train and test on mathematics problems, for at most 900 updates.
We measure forgetting only on held-out questions of the same kind.
Larger models, other tasks and longer training may plateau and forget differently, and we leave them to future work.

\paragraph{The measurement.}
Our measurement is conservative.
It counts a question as forgotten only if it was solved and then loses at least 9 of 32 correct answers, so it does not pick up smaller forgetting, or forgetting of questions that were never solved.
We check every 20 updates, so a question that is forgotten and learned again between two checks is not seen.

\paragraph{AGN.}
AGN moves answers from decided to undecided prompts, so it needs enough answers per prompt to move.
Its screen takes 4 answers per prompt, and we did not test a group size below $G = 8$.
With a fixed budget the cut in update noise is limited.
By the ratio $b_t$, AGN lowered the update-noise variance to 24\,\% to 35\,\% of the base algorithm's under Dr.~GRPO.
Cutting it further would require a learning-rate cut on top of AGN, which we did not test.
Under Dr.~GRPO, AGN is not separated from a learning-rate cut with the same update-noise variance by the ratio $b_t$ in forgetting or in accuracy (Table~\ref{tab:agn_vs_cut}).

\section{Conclusion}
In this work, we study within-task forgetting in RLVR, the loss of questions that a model solved earlier in the same run.
Our new measurement (Section~\ref{sec:measurement}) counts this forgetting beyond chance, the changes that re-sampling the same model produces.
We confirm that within-task forgetting exists at verl's default learning rate and is more than ten times larger at three times that rate.
The forgetting is first detected near the accuracy plateau and accumulates after it.
We test the KL distance as an explanation, and find that a KL penalty reduces the learning as much as the forgetting.
We then split each update into an expected update and update noise in continuations of Qwen3-0.6B runs, and find that the forgetting grows in proportion to the update-noise variance.
Based on this finding, we propose AGN, which cuts the update-noise variance using the same total budget of answers as the base algorithm.
It moves answers from prompts whose answers all agree to prompts whose answers differ.
At three times the default learning rate, AGN reduces the forgetting in all five settings and achieves higher accuracy in three of them.
Under Dr.~GRPO, AGN is not separated from a learning-rate cut with the same update-noise variance by the ratio $b_t$ in forgetting or accuracy, but its update keeps more of the expected update on two of the three models.
Future work may combine AGN with a learning-rate cut and test it on larger models and other tasks.

\bibliography{reference}

@article{yue2026does,
  title={Does reinforcement learning really incentivize reasoning capacity in llms beyond the base model?},
  author={Yue, Yang and Chen, Zhiqi and Lu, Rui and Zhao, Andrew and Wang, Zhaokai and Song, Shiji and Huang, Gao},
  journal={Advances in Neural Information Processing Systems},
  volume={38},
  pages={57654--57689},
  year={2026}
}

@article{cui2025entropy,
  title={The entropy mechanism of reinforcement learning for reasoning language models},
  author={Cui, Ganqu and Zhang, Yuchen and Chen, Jiacheng and Yuan, Lifan and Wang, Zhi and Zuo, Yuxin and Li, Haozhan and Fan, Yuchen and Chen, Huayu and Chen, Weize and others},
  journal={arXiv preprint arXiv:2505.22617},
  year={2025}
}

@article{qin2026learning,
  title={Learning to Solve, Forgetting to Retain: Correct-Set Turnover in RLVR},
  author={Qin, Chuanyu and Yang, Chenxu and Si, Qingyi and Gu, Naibin and Fu, Peng and Lin, Zheng},
  journal={arXiv preprint arXiv:2606.03087},
  year={2026}
}

@inproceedings{shenfeld2026rl,
  title={Rl's razor: Why online reinforcement learning forgets less},
  author={Shenfeld, Idan and Pari, Jyothish and Agrawal, Pulkit},
  booktitle={International Conference on Learning Representations},
  volume={2026},
  pages={59839--59864},
  year={2026}
}

@article{jaech2024openai,
  title={Openai o1 system card},
  author={Jaech, Aaron and Kalai, Adam and Lerer, Adam and Richardson, Adam and El-Kishky, Ahmed and Low, Aiden and Helyar, Alec and Madry, Aleksander and Beutel, Alex and Carney, Alex and others},
  journal={arXiv preprint arXiv:2412.16720},
  year={2024}
}

@article{guo2025deepseek,
  title={Deepseek-r1: Incentivizing reasoning capability in llms via reinforcement learning},
  author={Guo, Daya and Yang, Dejian and Zhang, Haowei and Song, Junxiao and Wang, Peiyi and Zhu, Qihao and Xu, Runxin and Zhang, Ruoyu and Ma, Shirong and Bi, Xiao and others},
  journal={arXiv preprint arXiv:2501.12948},
  year={2025}
}

@article{shao2024deepseekmath,
  title={Deepseekmath: Pushing the limits of mathematical reasoning in open language models},
  author={Shao, Zhihong and Wang, Peiyi and Zhu, Qihao and Xu, Runxin and Song, Junxiao and Bi, Xiao and Zhang, Haowei and Zhang, Mingchuan and Li, YK and Wu, Yang and others},
  journal={arXiv preprint arXiv:2402.03300},
  year={2024}
}

@article{yu2026dapo,
  title={Dapo: An open-source llm reinforcement learning system at scale},
  author={Yu, Qiying and Zhang, Zheng and Zhu, Ruofei and Yuan, Yufeng and Zuo, Xiaochen and Yue, Yu and Dai, Weinan and Fan, Tiantian and Liu, Gaohong and Liu, Lingjun and others},
  journal={Advances in Neural Information Processing Systems},
  volume={38},
  pages={113222--113244},
  year={2026}
}

@article{liu2025understanding,
  title={Understanding r1-zero-like training: A critical perspective},
  author={Liu, Zichen and Chen, Changyu and Li, Wenjun and Qi, Penghui and Pang, Tianyu and Du, Chao and Lee, Wee Sun and Lin, Min},
  journal={arXiv preprint arXiv:2503.20783},
  year={2025}
}

@article{yang2025qwen3,
  title={Qwen3 technical report},
  author={Yang, An and Li, Anfeng and Yang, Baosong and Zhang, Beichen and Hui, Binyuan and Zheng, Bo and Yu, Bowen and Gao, Chang and Huang, Chengen and Lv, Chenxu and others},
  journal={arXiv preprint arXiv:2505.09388},
  year={2025}
}

@article{schulman2017proximal,
  title={Proximal policy optimization algorithms},
  author={Schulman, John and Wolski, Filip and Dhariwal, Prafulla and Radford, Alec and Klimov, Oleg},
  journal={arXiv preprint arXiv:1707.06347},
  year={2017}
}

@incollection{mccloskey1989catastrophic,
  title={Catastrophic interference in connectionist networks: The sequential learning problem},
  author={McCloskey, Michael and Cohen, Neal J},
  booktitle={Psychology of learning and motivation},
  volume={24},
  pages={109--165},
  year={1989},
  publisher={Elsevier}
}

@article{kirkpatrick2017overcoming,
  title={Overcoming catastrophic forgetting in neural networks},
  author={Kirkpatrick, James and Pascanu, Razvan and Rabinowitz, Neil and Veness, Joel and Desjardins, Guillaume and Rusu, Andrei A and Milan, Kieran and Quan, John and Ramalho, Tiago and Grabska-Barwinska, Agnieszka and others},
  journal={Proceedings of the national academy of sciences},
  volume={114},
  number={13},
  pages={3521--3526},
  year={2017},
  publisher={National Academy of Sciences}
}

@article{ouyang2022training,
  title={Training language models to follow instructions with human feedback},
  author={Ouyang, Long and Wu, Jeffrey and Jiang, Xu and Almeida, Diogo and Wainwright, Carroll and Mishkin, Pamela and Zhang, Chong and Agarwal, Sandhini and Slama, Katarina and Ray, Alex and others},
  journal={Advances in neural information processing systems},
  volume={35},
  pages={27730--27744},
  year={2022}
}

@inproceedings{gorbatovski2025learn,
  title={Learn your reference model for real good alignment},
  author={Gorbatovski, Alexey and Shaposhnikov, Boris and Malakhov, Alexey and Surnachev, Nikita and Aksenov, Yaroslav and Maksimov, Ian and Balagansky, Nikita and Gavrilov, Daniil},
  booktitle={International Conference on Learning Representations},
  volume={2025},
  pages={59414--59451},
  year={2025}
}

@inproceedings{wortsman2022robust,
  title={Robust fine-tuning of zero-shot models},
  author={Wortsman, Mitchell and Ilharco, Gabriel and Kim, Jong Wook and Li, Mike and Kornblith, Simon and Roelofs, Rebecca and Lopes, Raphael Gontijo and Hajishirzi, Hannaneh and Farhadi, Ali and Namkoong, Hongseok and others},
  booktitle={2022 IEEE/CVF Conference on Computer Vision and Pattern Recognition (CVPR)},
  pages={7949--7961},
  year={2022},
  organization={IEEE}
}

@inproceedings{lin2024mitigating,
  title={Mitigating the alignment tax of rlhf},
  author={Lin, Yong and Lin, Hangyu and Xiong, Wei and Diao, Shizhe and Liu, Jianmeng and Zhang, Jipeng and Pan, Rui and Wang, Haoxiang and Hu, Wenbin and Zhang, Hanning and others},
  booktitle={Proceedings of the 2024 conference on empirical methods in natural language processing},
  pages={580--606},
  year={2024}
}

@inproceedings{li2026temporal,
  title={Temporal sampling for forgotten reasoning in llms},
  author={Li, Yuetai and Xu, Zhangchen and Jiang, Fengqing and Ramasubramanian, Bhaskar and Niu, Luyao and Lin, Bill Yuchen and Yue, Xiang and Poovendran, Radha},
  booktitle={Proceedings of the 64th Annual Meeting of the Association for Computational Linguistics (Volume 1: Long Papers)},
  pages={28309--28327},
  year={2026}
}

@inproceedings{bengio2020interference,
  title={Interference and generalization in temporal difference learning},
  author={Bengio, Emmanuel and Pineau, Joelle and Precup, Doina},
  booktitle={International Conference on Machine Learning},
  pages={767--777},
  year={2020},
  organization={PMLR}
}

@article{liu2020towards,
  title={Towards a practical measure of interference for reinforcement learning},
  author={Liu, Vincent and White, Adam and Yao, Hengshuai and White, Martha},
  journal={arXiv preprint arXiv:2007.03807},
  year={2020}
}

@article{zheng2026act,
  title={Act only when it pays: Efficient reinforcement learning for llm reasoning via selective rollouts},
  author={Zheng, Haizhong and Zhou, Yang and Bartoldson, Brian and Kailkhura, Bhavya and Lai, Fan and Zhao, Jiawei and Chen, Beidi},
  journal={Advances in Neural Information Processing Systems},
  volume={38},
  pages={124321--124346},
  year={2026}
}

@inproceedings{bae2026online,
  title={Online difficulty filtering for reasoning oriented reinforcement learning},
  author={Bae, Sanghwan and Hong, Jiwoo and Lee, Min Young and Kim, Hanbyul and Nam, JeongYeon and Kwak, Donghyun},
  booktitle={Proceedings of the 19th Conference of the European Chapter of the Association for Computational Linguistics (Volume 1: Long Papers)},
  pages={700--719},
  year={2026}
}

@article{chen2025self,
  title={Self-evolving curriculum for llm reasoning},
  author={Chen, Xiaoyin and Lu, Jiarui and Kim, Minsu and Zhang, Dinghuai and Tang, Jian and Pich{\'e}, Alexandre and Gontier, Nicolas and Bengio, Yoshua and Kamalloo, Ehsan},
  journal={arXiv preprint arXiv:2505.14970},
  year={2025}
}

@article{xiong2025reinforce,
  title={Reinforce-ada: An adaptive sampling framework under non-linear rl objectives},
  author={Xiong, Wei and Ye, Chenlu and Liao, Baohao and Dong, Hanze and Xu, Xinxing and Monz, Christof and Bian, Jiang and Jiang, Nan and Zhang, Tong},
  journal={arXiv preprint arXiv:2510.04996},
  year={2025}
}

@article{li2025knapsack,
  title={Knapsack rl: Unlocking exploration of llms via optimizing budget allocation},
  author={Li, Ziniu and Chen, Congliang and Yang, Tianyun and Ding, Tian and Sun, Ruoyu and Zhang, Ge and Huang, Wenhao and Luo, Zhi-Quan},
  journal={arXiv preprint arXiv:2509.25849},
  year={2025}
}

@article{he2025nondeterminism,
  title   = {Defeating Nondeterminism in {LLM} Inference},
  author  = {He, Horace and {Thinking Machines Lab}},
  journal = {Thinking Machines Lab: Connectionism},
  year    = {2025},
  month   = sep,
  doi     = {10.64434/tml.20250910},
  url     = {https://thinkingmachines.ai/blog/defeating-nondeterminism-in-llm-inference/}
}

@misc{loshchilov2019decoupledweightdecayregularization,
      title={Decoupled Weight Decay Regularization}, 
      author={Ilya Loshchilov and Frank Hutter},
      year={2019},
      eprint={1711.05101},
      archivePrefix={arXiv},
      primaryClass={cs.LG},
      url={https://arxiv.org/abs/1711.05101}, 
}

@inproceedings{sheng2025hybridflow,
  title={Hybridflow: A flexible and efficient rlhf framework},
  author={Sheng, Guangming and Zhang, Chi and Ye, Zilingfeng and Wu, Xibin and Zhang, Wang and Zhang, Ru and Peng, Yanghua and Lin, Haibin and Wu, Chuan},
  booktitle={Proceedings of the Twentieth European Conference on Computer Systems},
  pages={1279--1297},
  year={2025}
}

@article{zhang2025speed,
  title={Speed-rl: Faster training of reasoning models via online curriculum learning},
  author={Zhang, Ruiqi and Arora, Daman and Mei, Song and Zanette, Andrea},
  journal={arXiv preprint arXiv:2506.09016},
  year={2025}
}

@inproceedings{nguyen2026adaptive,
  title={Adaptive rollout allocation for online reinforcement learning with verifiable rewards},
  author={Nguyen, Trung Hieu and Nguyen, Bao and Ma, Wenao and Zhao, Yuzhi and She, Ruifeng and Nguyen, Viet Anh},
  booktitle={International Conference on Learning Representations},
  volume={2026},
  pages={136100--136132},
  year={2026}
}

@misc{openai2024learning,
  author       = {{OpenAI}},
  title        = {Learning to Reason with {LLMs}},
  year         = {2024},
  howpublished = {\url{https://openai.com/index/learning-to-reason-with-llms/}}
}

@inproceedings{kwon2023efficient,
  title={Efficient memory management for large language model serving with pagedattention},
  author={Kwon, Woosuk and Li, Zhuohan and Zhuang, Siyuan and Sheng, Ying and Zheng, Lianmin and Yu, Cody Hao and Gonzalez, Joseph and Zhang, Hao and Stoica, Ion},
  booktitle={Proceedings of the 29th symposium on operating systems principles},
  pages={611--626},
  year={2023}
}

@article{hendrycksmath2021,
    title={Measuring Mathematical Problem Solving With the MATH Dataset},
    author={Dan Hendrycks
    and Collin Burns
    and Saurav Kadavath
    and Akul Arora
    and Steven Basart
    and Eric Tang
    and Dawn Song
    and Jacob Steinhardt},
    journal={arXiv preprint arXiv:2103.03874},
    year={2021}
}

@article{zhang2026beyond,
  title={Beyond precision: Training-inference mismatch is an optimization problem and simple lr scheduling fixes it},
  author={Zhang, Yaxiang and Li, Yingru and Liu, Jiacai and Xu, Jiawei and Li, Ziniu and Liu, Qian and Li, Haoyuan},
  journal={arXiv preprint arXiv:2602.01826},
  year={2026}
}

@article{kingma2014adam,
  title={Adam: A method for stochastic optimization},
  author={Kingma, Diederik P and Ba, Jimmy},
  journal={arXiv preprint arXiv:1412.6980},
  year={2014}
}

@article{grattafiori2024llama,
  title={The llama 3 herd of models},
  author={Grattafiori, Aaron and Dubey, Abhimanyu and Jauhri, Abhinav and Pandey, Abhinav and Kadian, Abhishek and Al-Dahle, Ahmad and Letman, Aiesha and Mathur, Akhil and Schelten, Alan and Vaughan, Alex and others},
  journal={arXiv preprint arXiv:2407.21783},
  year={2024}
}

@article{schulman2015high,
  title={High-dimensional continuous control using generalized advantage estimation},
  author={Schulman, John and Moritz, Philipp and Levine, Sergey and Jordan, Michael and Abbeel, Pieter},
  journal={arXiv preprint arXiv:1506.02438},
  year={2015}
}

@article{lambert2024tulu,
  title={Tulu 3: Pushing frontiers in open language model post-training},
  author={Lambert, Nathan and Morrison, Jacob and Pyatkin, Valentina and Huang, Shengyi and Ivison, Hamish and Brahman, Faeze and Miranda, Lester James V and Liu, Alisa and Dziri, Nouha and Lyu, Shane and others},
  journal={arXiv preprint arXiv:2411.15124},
  year={2024}
}

@article{smith2017don,
  title={Don't decay the learning rate, increase the batch size},
  author={Smith, Samuel L and Kindermans, Pieter-Jan and Ying, Chris and Le, Quoc V},
  journal={arXiv preprint arXiv:1711.00489},
  year={2017}
}

@misc{shen2026endogenousforgettingrlposttraining,
      title={Endogenous Forgetting in RL Post-Training}, 
      author={Jingyan Shen and Stephanie Milani and Akshay Krishnamurthy and Jordan T. Ash},
      year={2026},
      eprint={2611.35529},
      archivePrefix={arXiv},
      primaryClass={cs.LG},
      url={https://arxiv.org/abs/2611.35529},  
}
\bibliographystyle{icml2026}

\newpage
\appendix
\onecolumn

\section{Prior measurement rules on our runs}
\label{app:allcorrect}

We argue that a count of forgotten questions without a chance count reads forgetting where there is none (Section~\ref{sec:measurement}). We test this by checking the forgetting measurement rules of \citet{li2026temporal} and \citet{qin2026learning} on our models and configurations.

\subsection{The greedy rule (Temporal Forgetting Score)}
\label{app:greedy}

\citet{li2026temporal} introduce the Temporal Forgetting Score.
At each checkpoint of a training run, they record one greedy answer for each question.
A question counts as forgotten if its greedy answer is wrong at the final checkpoint $T$ but was correct at some earlier checkpoint $s < T$.
They define the Temporal Forgetting Score as the share of forgotten questions in the dataset.
However, \citet{he2025nondeterminism} show that even greedy answers are not deterministic: for example, how many requests the inference server handles at once can change the greedy answer.

We apply the Temporal Forgetting Score to the five Qwen3-0.6B-Base runs of Table~\ref{tab:unsolving} at $\eta = 10^{-6}$.
At every checkpoint from step 100 to step 900 (one checkpoint per 20 steps, resulting in 41 checkpoints in total), we record one greedy answer for every question in the validation set (500 questions), with all 500 sent to vLLM in one call.

\paragraph{The score grows with the number of checkpoints.}
We compute the Temporal Forgetting Score with different numbers of checkpoints (2, 3, 5, 9 and 41), all ending at step 900 (Table~\ref{tab:greedy_grows_with_checkpoints}).
We observe that the score grows with the number of checkpoints: 7.7\% of the questions with 2 checkpoints, 16.9\% with 9 and 20.7\% with 41.
This growth is expected even without forgetting.
Because greedy answers are not deterministic, a question can be answered correctly at an earlier checkpoint by luck, and then count as forgotten if it is wrong at the final checkpoint.
The more earlier checkpoints we check, the more likely a question is to be answered correctly by luck at one of them.

\begin{table}[H]
\caption{Temporal Forgetting Score of \citet{li2026temporal} (\%) with different numbers of checkpoints, all ending at step 900, on the five Qwen3-0.6B-Base runs at $\eta = 10^{-6}$ (mean over the runs with its 95\,\% $t$-interval). The checkpoints are steps 500 and 900 for 2, steps 100, 500 and 900 for 3, and every 200, 100 or 20 steps from step 100 for 5, 9 and 41.}
\label{tab:greedy_grows_with_checkpoints}
\vskip 0.1in
\centering
\footnotesize
\setlength{\tabcolsep}{4pt}
\begin{tabular}{@{}lccccc@{}}
\toprule
Number of  checkpoints & 2 & 3 & 5 & 9 & 41 \\
\midrule
Score (\%) & 7.68 [6.41, 8.95] & 11.40 [9.82, 12.98] & 14.40 [13.29, 15.51] & 16.92 [15.31, 18.53] & 20.72 [20.07, 21.37] \\
\bottomrule
\end{tabular}
\end{table}

\paragraph{The score reports forgetting on an unchanged model.}
We generate greedy answers for every question at the final checkpoint $T$ with 8 other call sizes (250, 125, 100, 50, 25, 20, 10 and 5 questions per vLLM call), and compare each with the single call of all 500 questions.
Each greedy decoding uses the same checkpoint $T$, and the difference is only how vLLM is called.
The results show that using a different call size makes 6.4\% to 7.2\% of the questions differ in correctness, while accuracy stays at about 73\% (Table~\ref{tab:callsize}).
If we treat the nine evaluations as nine checkpoints, the Temporal Forgetting Score reads 8.4\% (500 per call as the final checkpoint), although the model is unchanged.
In practice, we do not know how many requests the inference server handles at a time.
It might also split the requests across GPUs and call vLLM with different numbers of questions.
Greedy answers can therefore differ even on the same checkpoint.

\begin{table}[H]
\caption{Greedy evaluations of the same step-900 checkpoint with different numbers of questions per vLLM call, on the five Qwen3-0.6B-Base runs at $\eta = 10^{-6}$ (mean over the runs, with 95\,\% $t$-intervals within $\pm 1.8$ points for accuracy and $\pm 2.5$ points for the second row). Against 500 per call: the share of questions whose greedy answer differs in correctness from the evaluation with 500 questions per call. }
\label{tab:callsize}
\vskip 0.1in
\centering
\footnotesize
\setlength{\tabcolsep}{4pt}
\begin{tabular}{@{}lccccccccc@{}}
\toprule
Questions per call & 500 & 250 & 125 & 100 & 50 & 25 & 20 & 10 & 5 \\
\midrule
Greedy accuracy (\%) & 73.20 & 73.24 & 73.20 & 72.60 & 73.68 & 73.80 & 73.44 & 73.52 & 73.24 \\
Against 500 per call (\%) & -- & 6.68 & 6.48 & 7.16 & 7.20 & 6.44 & 6.88 & 6.64 & 6.76 \\
\bottomrule
\end{tabular}
\end{table}

\textbf{Not claimed.} We do not claim anything further, particularly regarding the numbers in \citet{li2026temporal}. Their models, data and inference settings differ. We test one model at one learning rate. On the same weights, we vary only the call size, not the hardware or the parallelism. We do not claim that greedy answers vary when inference does not depend on the batch~\citep{he2025nondeterminism}.

\subsection{The all-correct rule}
\label{app:allcorrect_rule}

\citet{qin2026learning} call a question mastered at a step if all $K$ of its sampled answers are correct, with $K = 8$. 
A mastered question is called regressed if at a later step the sampled answers are not all correct.
They measure forgetting using the regression rate, which is the share of the mastered questions that are regressed.

\paragraph{The rule reports forgetting on an unchanged model.}
Section~\ref{subsec:update_noise} starts 8 continuations from the same step-100 checkpoint.
Their first 20 steps only estimate AdamW's $v$ and do not change the weights.
Their checks after these steps, with the run's own check at step 100, give nine checks of the same weights per run.
Each check has 32 answers for each question, and the rule uses 8 of them, averaged over every choice of the 8.

\begin{table}[H]
\caption{The all-correct rule of \citet{qin2026learning} ($K = 8$) and our count, between checks of the same step-100 weights, on the five Qwen3-0.6B-Base runs at $\eta = 3\times10^{-6}$. Check 1 is the run's own check at step 100, and checks 2 to 9 are those of its eight continuations after 20 steps that do not move the weights. All-correct rule: the share of the questions mastered at check 1 that are not mastered at the later check (mean over the runs, with 95\,\% $t$-intervals within $\pm 0.9$ points for accuracy and $\pm 2.5$ for regressed). Our count: the questions solved at check 1 (1,463 over the five runs) that lose at least 9 correct answers at the later check, summed over the five runs. Its chance shuffles each question's 64 answers between the two checks, and forgotten beyond chance is the difference. }
\label{tab:allcorrect_same}
\vskip 0.1in
\centering
\footnotesize
\setlength{\tabcolsep}{4pt}
\begin{tabular}{@{}lccccccccc@{}}
\toprule
Check & 1 & 2 & 3 & 4 & 5 & 6 & 7 & 8 & 9 \\
\midrule
Accuracy (\%) & 68.58 & 68.51 & 68.54 & 68.60 & 68.68 & 68.55 & 68.46 & 68.32 & 68.38 \\
\midrule
All-correct rule: regressed (\% of mastered) & -- & 16.83 & 17.28 & 16.67 & 16.34 & 17.06 & 17.14 & 17.08 & 16.93 \\
\midrule
Our count: forgotten (questions) & -- & 6 & 5 & 3 & 6 & 4 & 3 & 1 & 2 \\
Our count: chance (questions) & -- & 3.6 & 3.4 & 3.5 & 3.3 & 3.7 & 3.6 & 3.4 & 3.6 \\
Our count: forgotten beyond chance (questions) & -- & 2.4 & 1.6 & $-$0.5 & 2.7 & 0.3 & $-$0.6 & $-$2.4 & $-$1.6 \\
\bottomrule
\end{tabular}
\end{table}

With the rule of \citet{qin2026learning}, 16.3\% to 17.3\% of the questions mastered at check 1 read as regressed at each later check, although the weights never changed (Table~\ref{tab:allcorrect_same}).
On the same checks, our count of forgotten beyond chance is between $-2.4$ and $+2.7$ questions per check.
The mean of forgotten beyond chance is 0.24 questions, about 0.02\% of the 1,463 questions solved at check 1.

\textbf{Not claimed.}  We do not claim anything about the numbers in \citet{qin2026learning}. Their models, data and answers differ, and the distance between their two steps is not given. The reading on the same weights depends on the pass rates of the questions, so it does not estimate how much of their numbers is chance.

\newpage
\section{Defining and detecting the plateau}
\label{app:plateau}

\subsection{Other definitions of $t^*$}
We defined $t^*$ as the first checkpoint with 95\% of the gain in validation accuracy from the first checkpoint to the last (Section~\ref{subsec:exist_when}). To ask whether forgetting shows up before or after the plateau, we move $t^*$ to 90\% and 99\% of the gain and repeat the split. We measure this gain to the highest accuracy instead of the last checkpoint, because forgetting can lower the accuracy at the last checkpoint and move $t^*$ earlier.

\textbf{Counts.} We call a count above its chance when the test of Section~\ref{sec:measurement} gives a P-value below 0.01, with the five seeds added together. We do not lower this threshold for testing the following three counts:
(i) The window count $|F(s)|$ against $E(s)$, summed over the windows from $s = 20$ that end by $t^*$ (before) or start at or after $t^*$ (after).
(ii) The stably solved count $|F(s) \cap S(s-\Delta) \cap S(s-2\Delta)|$, from $s = 40$: only questions solved at three checkpoints in a row. Its chance sums the terms of $E(s)$ over these questions only. This removes most of the effect of rising questions. On Qwen3-0.6B at $5\times10^{-7}$ (Peak 95\%), count (i) before $t^*$ is 0.110\% of the solved questions per window below its chance, and count (ii) only 0.004\%.
(iii) Once per run: $|F(20, t^*)|$ against $E(20, t^*)$ before $t^*$, and $|F(t^*, T)|$ against $E(t^*, T)$ after it.

\begin{table}[H]
\caption{Where forgetting is first detected, for four choices of $t^*$. \emph{Final}: 95\% of the gain to the last checkpoint, as in Table~\ref{tab:unsolving}. \emph{Peak}: 90\%, 95\% or 99\% of the gain to the highest three-checkpoint mean of accuracy. B: count (i), (ii) or (iii) is above chance before $t^*$. A: none is, but count (i) or (iii) is above chance after $t^*$. A$^\dagger$: same as A, but the counts before $t^*$ were too weak to detect forgetting at the rate seen after $t^*$ (80\% power). --: neither. Brackets give the steps of $t^*$ over the five seeds.}
\label{tab:plateau_readings}
\vskip 0.1in
\centering
\footnotesize
\setlength{\tabcolsep}{5pt}
\begin{tabular}{@{}llcccc@{}}
\toprule
Model & $\eta$ & Final 95\% & Peak 90\% & Peak 95\% & Peak 99\% \\
\midrule
0.6B & $3\times10^{-6}$ & A (20--40) & A (40--60) & B (60--80) & B (80--120) \\
0.6B & $10^{-6}$ & A (340--380) & A$^\dagger$ (180--260) & A (340--380) & B (600--880) \\
0.6B & $5\times10^{-7}$ & -- (460--600) & A$^\dagger$ (340--380) & -- (520--620) & -- (720--820) \\
\addlinespace
1.7B & $3\times10^{-6}$ & A (20--100) & A (60--140) & B (80--200) & B (140--340) \\
1.7B & $10^{-6}$ & B (420--680) & A$^\dagger$ (300--380) & B (380--580) & B (560--880) \\
1.7B & $5\times10^{-7}$ & -- (580--700) & -- (420--520) & -- (580--680) & -- (740--860) \\
\bottomrule
\end{tabular}
\end{table}

\textbf{Result.} With $t^*$ at Peak 90\%, no setting shows forgetting before $t^*$. With $t^*$ at Peak 99\%, all four settings with detectable forgetting do (Table~\ref{tab:plateau_readings}, a descriptive reading).
With the $t^*$ of Table~\ref{tab:unsolving}, the window count is slightly above chance before $t^*$ on Qwen3-1.7B at $10^{-6}$, but not clearly (P-value 0.17). The stably solved count detects it (22 against 9.5), which gives the B in the Final 95\% column of Table~\ref{tab:plateau_readings}.
With $t^*$ at Peak 90\%, forgetting is also detected after $t^*$ on Qwen3-0.6B at $5\times10^{-7}$ (11 against 3.8), and in no other column.

\subsection{AGN's plateau detector}\label{app:detector}

Table~\ref{tab:detector} lists the step at which AGN's plateau detector (Section~\ref{subsec:agn}) fired in each run, next to the unchanged run's $t^*$.
Over the 25 runs it fired on average 30 steps away from $t^*$: after $t^*$ in 17 runs, by 2 to 41 steps, and before $t^*$ in 8 runs, by 13 to 91 steps.
It fired within 20 steps of $t^*$ in 9 runs and within 40 steps in 20 runs.
In every run, the detector fired after at least 84\% of the gain had been made (last column of Table~\ref{tab:detector}).

\begin{table}[H]
\caption{The detector against $t^*$ in the 25 runs, seeds 0 to 4 in this order.
The detector fires during training.
The plateau step $t^*$ of the unchanged run is known only afterwards.
The last column is the share of the unchanged run's gain from step 0 to step 300 that was made by the last check before the switch.
Above 100\,\%, the accuracy at that check was higher than at step 300.}
\label{tab:detector}
\centering
\small
\begin{tabular}{@{}llll@{}}
\toprule
Setting & Detector fired at step & $t^*$ of the unchanged run & Share of the gain made (\%) \\
\midrule
Dr.~GRPO, Qwen3-0.6B & 62, 67, 63, 64, 65 & 60, 80, 100, 40, 60 & 98, 94, 92, 100, 100 \\
Dr.~GRPO, Qwen3-1.7B & 85, 89, 85, 82, 76 & 120, 180, 80, 80, 100 & 95, 84, 97, 96, 90 \\
Dr.~GRPO, Llama-3.2-1B-Instruct & 59, 58, 61, 57, 58 & 20, 20, 20, 20, 20 & 105, 109, 106, 106, 104 \\
PPO, Qwen3-0.6B & 70, 75, 87, 76, 78 & 40, 60, 60, 60, 40 & 103, 97, 97, 96, 102 \\
DAPO, Qwen3-0.6B & 72, 67, 68, 69, 67 & 60, 120, 120, 60, 140 & 97, 91, 91, 96, 92 \\
\bottomrule
\end{tabular}
\end{table}

\newpage
\section{The optimizer, the expected update and the update noise}
\label{app:expected_update}

All actors use verl's default optimizer settings: AdamW~\citep{loshchilov2019decoupledweightdecayregularization} with $\beta_1=0.9$, $\beta_2=0.999$, $\varepsilon=10^{-8}$ and weight decay 0.01, with gradients clipped to a global norm of 1.0. The learning rate is constant, with no warm-up and no decay. It is $\eta=10^{-6}$ (verl's default), $5\times10^{-7}$ or $3\times10^{-6}$, as stated for each experiment. Each update takes one optimizer step on the whole batch (one epoch, with the mini-batch equal to the batch). Under PPO, the critic uses AdamW with the same settings and a default learning rate of $10^{-5}$.

With AdamW's second moment held fixed at $v$, each step's update can be written in full as follows:
\begin{equation}
\Delta\theta_t=-\underbrace{\eta\,\frac{\sum_k w_k\,\bar g_{t-k}}{\sqrt{v}+\varepsilon}}_{\text{expected update}}\;-\;\underbrace{\eta\,\frac{\sum_k w_k\,\xi_{t-k}}{\sqrt{v}+\varepsilon}}_{\text{update noise}}\;-\;\underbrace{\eta\lambda\theta_t}_{\text{weight decay}}.
\label{eq:delta_theta_t}
\end{equation}
Here $w_k=(1-\beta_1)\beta_1^{k}/(1-\beta_1^{t})$ are the momentum weights. They average the past batch gradients $\hat g_{t-k}=\bar g_{t-k}+\xi_{t-k}$ and sum to one, and $\lambda$ is the weight decay. Throughout this work we use verl's defaults, $\beta_1=0.9$ and $\lambda=0.01$. Without momentum ($\beta_1=0$) and weight decay ($\lambda=0$), the step is Equation~\eqref{eq:update}.

\subsection{Dropping momentum and weight decay}
\label{app:weight_decay}
Most continuations of Section~\ref{subsec:update_noise} set the expected update and the update noise independently through $\eta$ and $P$, so the analysis needs only how each term scales with $\eta$ and $P$. The continuations run with both momentum and weight decay, and the analysis drops them because neither changes the scaling of the two terms.

\paragraph{Momentum.}
Momentum makes each step a blend of the current and recent batch gradients, with weights $w_k$ that shrink by a factor $\beta_1=0.9$ for each step back. These weights depend on neither $\eta$ nor $P$. The expected update then becomes the same blend of recent expected updates. Each of them is proportional to $\eta$ and does not depend on $P$ (Appendix~\ref{app:scaling_of_two_terms}), so the blend is too. The update noise of different steps is independent, because each step samples new prompts and answers. The variance of each scales as $\eta^2/P$ (Appendix~\ref{app:scaling_of_two_terms}), so the variance of their blend does too. Momentum therefore does not change how the two terms scale, and we drop it.

\paragraph{Weight decay.}
Weight decay can be dropped for three reasons. First, it depends only on the current weights, not on the sampled prompts and answers, so it adds nothing to the update noise. Second, it behaves like the expected update: it doubles when $\eta$ doubles and does not change with $P$. Keeping it would add to the expected update without changing how that term scales. Third, it is small: at $\eta=3\times10^{-6}$ it shrinks each weight by $\eta\lambda=3\times10^{-8}$ of itself per update, about 0.0006\% over the 200 updates of a continuation.

\subsection{Scaling of the two terms}
\label{app:scaling_of_two_terms}
Without momentum and weight decay, the step is Equation~\eqref{eq:update}. Its two terms share the factor $\eta/(\sqrt{v}+\varepsilon)$, so with $v$ fixed they differ only through $\bar g_t$ and $\xi_t$. At step $t$ the trainer draws $P$ prompts and $G$ answers to each prompt. The batch gradient is the average of the $P$ prompts' estimates, $\hat g_t=\frac1P\sum_{i=1}^{P} g_{t,i}$, with
\begin{equation*}
g_{t,i}=\frac1G\sum_{j=1}^{G}\bigl(r_{ij}-\bar r_i\bigr)\,s_{ij},
\end{equation*}
the estimate of prompt $i$ from its $G$ answers. Here $r_{ij}$ is the reward of answer $j$ to prompt $i$, $\bar r_i$ is the mean reward of the $G$ answers, and $s_{ij}$ is the gradient of the answer's log-probability, with Dr.~GRPO's constant normalization.

\paragraph{The expected update.}

For answer $j$, the rewards of the other answers are independent of $s_{ij}$, and $\mathbb{E}[s_{ij}]=0$. Only answer $j$'s own share of the mean, $r_{ij}/G$, is correlated with $s_{ij}$, so $\mathbb{E}\bigl[(r_{ij}-\bar r_i)\,s_{ij}\bigr]=\frac{G-1}{G}\,\mathbb{E}[r_{ij}s_{ij}]$. By the policy gradient theorem, $\mathbb{E}[r_{ij}s_{ij}]$ is the gradient of the expected reward, up to Dr.~GRPO's constant. Every prompt's estimate therefore has the same expected value, $\frac{G-1}{G}$ times the policy gradient. The average of $P$ estimates with the same expected value has that expected value too, whatever $P$ is. So the expected gradient $\bar g_t$ does not depend on $P$, and it depends on $G$ only through $(G-1)/G$. In the continuations of Section~\ref{subsec:update_noise}, $G=8$ in every setting, so this factor is $7/8$ throughout. With $v$ and $G$ fixed, the expected update $\eta\,\bar g_t/(\sqrt{v}+\varepsilon)$ is proportional to $\eta$ and does not depend on $P$.

The Noise $\times1.5$ and Noise $\times2$ continuations of Section~\ref{subsec:update_noise} multiply each answer's advantage by $1+\delta z_{ij}$, with $z_{ij}=\pm1$ drawn at random for each answer. Since $\mathbb{E}[z_{ij}]=0$, this leaves the expected update unchanged and adds only gradient noise.

\paragraph{The update noise.}
The gradient noise $\xi_t=\hat g_t-\bar g_t=\frac1P\sum_{i}\bigl(g_{t,i}-\bar g_t\bigr)$ is an average of $P$ independent errors with mean zero. Averaging $P$ independent errors divides their variance by $P$, so $\mathrm{Cov}(\xi_t)=\Sigma_t/P$, where $\Sigma_t$ is the covariance of a single estimate $g_{t,i}$. This covariance has two parts, one from drawing the prompts and one from sampling their answers:
\begin{equation*}
\Sigma_t=\underbrace{\mathrm{Cov}_x\bigl(\mathbb{E}[g_{t,i}\mid x]\bigr)}_{\text{prompt part}}+\underbrace{\mathbb{E}_x\bigl[\mathrm{Cov}(g_{t,i}\mid x)\bigr]}_{\text{answer part}},
\end{equation*}
where $x$ is the prompt. 

Let $\mu_x$ be the pass rate of prompt $x$. This is also its expected reward, because each answer gets reward 1 if correct and 0 otherwise. The expected estimate of prompt $x$ is $\mathbb{E}[g_{t,i}\mid x]=\frac{G-1}{G}\nabla\mu_x$, up to Dr.~GRPO's constant, so the prompt part is $\bigl(\frac{G-1}{G}\bigr)^2\mathrm{Cov}_x(\nabla\mu_x)$. It comes from how much the prompts' own gradients differ, and it does not shrink with $G$.

The answer part comes from sampling the $G$ answers to each prompt. For large $G$ it is about
\begin{equation*}
\frac1G\,\mathbb{E}_x\Bigl[\mathrm{Cov}\bigl((r-\mu_x)\,u\mid x\bigr)\Bigr],
\end{equation*}
where $r$ and $u$ are the reward and log-probability gradient of one answer to $x$. It therefore shrinks as $1/G$. A prompt with pass rate 0 or 1 has $r=\mu_x$ for every answer and adds nothing to it, so the answer part comes from prompts whose answers can disagree. 

With $v$ fixed, the update noise $\eta\,\xi_t/(\sqrt{v}+\varepsilon)$ has covariance $\eta^2 D\,\Sigma_t D/P$, where $D=\mathrm{diag}\bigl(1/(\sqrt{v}+\varepsilon)\bigr)$. At fixed $v$ and $G$, its variance therefore scales as $\eta^2/P$.

\newpage
\section{Why AdamW scales the update noise back up}
\label{app:adam_noise_cut}

Section~\ref{subsec:agn} states that AdamW would scale AGN's update noise back up if left alone, and Section~\ref{subsec:update_noise} keeps AdamW's second moment fixed for the same reason. 

Under SGD, a cut in the gradient noise shrinks only the update noise of the step.
However, that is not the case for AdamW, as it divides each step by $\sqrt{v}$, where $v$ depends on the gradient noise itself.
Appendix~\ref{app:snr} first measures what portion of the gradient is noise after the plateau.
Appendix~\ref{app:noise_cut} then shows how AdamW responds to a cut in gradient noise when the gradient is mostly noise.

\subsection{How much of the gradient is noise}
\label{app:snr}

\textbf{Strategy.} We write each batch's gradient as $g_b = \bar g + \xi_b$, where $\bar g$ is the expected gradient and $\xi_b$ is the batch's gradient noise, with $\mathbb{E}[\xi_b] = 0$ and $\xi_b$ independent across batches. 
We note that $v$ is a moving average of the squared gradient, and that
\[
\mathbb{E}[\|g_b\|^2] = \|\bar g\|^2 + 2\langle \bar g, \mathbb{E}[\xi_b]\rangle + \mathbb{E}[\|\xi_b\|^2] = \|\bar g\|^2 + \mathbb{E}[\|\xi_b\|^2].
\]
So the squared gradient has a signal component $\|\bar g\|^2$ and a noise component $\mathbb{E}[\|\xi_b\|^2]$.
If the noise component dominates, then $v$ is set by the gradient noise.
We therefore estimate the signal share of the gradient, $\|\bar g\|^2/\mathbb{E}[\|g_b\|^2]$.

\textbf{Setup.} At each checkpoint from step 40 to step 300 of the five Qwen3-0.6B-Base runs with $\eta = 3\times10^{-6}$, we draw $K = 16$ independent batches.
Each batch has 64 prompts with 8 answers per prompt, as in training.
We compute the training gradient for each batch, but do not update the weights.
This gives $K$ gradients $g_1,\dots,g_K$ for the same model checkpoint.

\textbf{Estimating $\|\bar{g}\|^2$.} The denominator of the signal share is easy to estimate, as $\frac{1}{K}\sum_b \| g_b \|^2$ is an unbiased estimator of $\mathbb{E}[\| g_b\|^2]$.
The numerator cannot be computed directly, as we never observe $\bar{g}$ itself. 
An intuitive estimate is to average the $K$ batch gradients, which reduces the noise, and take the squared norm of the average. However, this is not a good estimate as it keeps part of the noise. 
To see why, we first expand it into products of pairs of batches
\begin{equation}
\Big\|\frac{1}{K}\sum_b g_b\Big\|^2 =\frac{1}{K^2} \left( \sum_b \|g_b\|^2 + \sum_{b\neq c} \langle g_b, g_c\rangle \right).
\label{eq:d1}
\end{equation}
For two distinct batches
\[
\langle g_b, g_c\rangle = \|\bar g\|^2 + \langle \bar g, \xi_c\rangle + \langle \xi_b, \bar g\rangle + \langle \xi_b, \xi_c\rangle
\]
The last three terms have expectation zero, because $\xi_b$ and $\xi_c$ have mean zero and are independent.
So each of the $K(K-1)$ products of distinct batches has expectation $\|\bar g\|^2$.

The product of a batch with itself $\|g_b\|^2 = \|\bar g\|^2 + 2\langle \bar g, \xi_b\rangle + \|\xi_b\|^2$ keeps its own noise $\|\xi_b\|^2$ and so does not average out. Since we have $K$ such products, and $K(K-1)$ products of distinct batches, the expectation of Equation (\ref{eq:d1}) is 
\[
\mathbb{E}\Big[\Big\|\frac{1}{K}\sum_b g_b\Big\|^2\Big] = \|\bar{g}\|^2 + \frac{1}{K} \mathbb{E}[\| \xi_b\|^2]
\]
Thus we see that averaging divides the noise by $K$ but does not fully remove it. 
We therefore drop the products of each batch with itself and average only the products of distinct batches.
Since $\|\sum_b g_b\|^2$ contains every product, including those of each batch with itself, the sum over distinct batches is $\|\sum_b g_b\|^2 - \sum_b \|g_b\|^2$, and the average is such that
\begin{equation}
\|\bar g\|^2 \approx \frac{1}{K(K-1)}\sum_{b\neq c} \langle g_b, g_c\rangle = \frac{\big\|\sum_b g_b\big\|^2-\sum_b\|g_b\|^2}{K(K-1)}.
\end{equation}

\textbf{Results.} The signal share of one batch's gradient, $\|\bar g\|^2\big/\tfrac1K\sum_b\|g_b\|^2$, is at most 0.4\,\% at every check from step 40 to 300 (0.25\,\% $[-0.31, 0.81]$ at step 100). Computed after AdamW's normalization, it is at most 0.07\,\%.
One batch's gradient is therefore noise to within 1\,\%, and $(\eta\|\hat g_t\|)^2$ measures the update-noise variance.
With the expected update doubled, the signal share would still be below 2\,\%.
So after the plateau, AdamW's second moment $v$ is set almost entirely by the gradient noise.

\subsection{How cutting the gradient noise impacts the update}
\label{app:noise_cut}

Take coordinate $j$ of AdamW's step, ignoring momentum and $\varepsilon$.
Then we have that:

\begin{equation}
    \Delta \theta_{t,j} = - \eta \left( \frac{\bar{g}_j}{\sqrt{v_j}} + \frac{\xi_j}{\sqrt{v_j}}\right) = -\eta \frac{\bar{g}_j}{\sqrt{v_j}}-\eta \frac{\xi_j}{\sqrt{v_j}}
    \label{noise_cut_1}
\end{equation}

We have that $\mathbb{E}[g_j^2] = \mathbb{E}[\bar{g}_j^2 + 2 \bar{g}_j \xi_j + \xi_j^2] = \bar{g}_j^2 + \mathrm{Var}(\xi_j)$.
Since the gradient is almost all noise (Appendix~\ref{app:snr}), $v_j \approx \mathrm{Var}(\xi_j)$.

Now consider a cut in gradient noise by a constant $c$, such that $\xi$ becomes $c \xi$ and its variance becomes $c^2  \mathrm{Var}(\xi_j)$. Once $v_j$ has tracked this new gradient noise, $v_j^c \approx c^2 v_j$.
Thus, the update becomes:

\begin{equation}
    \Delta\theta^c_{t,j} = -\eta\,\frac{\bar g_j + c\,\xi_j}{\sqrt{v^c_j}} \approx -\eta\,\frac{\bar g_j + c\,\xi_j}{c\sqrt{v_j}} = -\frac{\eta}{c}\,\frac{\bar g_j}{\sqrt{v_j}} - \eta\,\frac{\xi_j}{\sqrt{v_j}}
    \label{noise_cut_2}
\end{equation}

Comparing Equations~\eqref{noise_cut_1} and~\eqref{noise_cut_2}, we see that a cut in gradient noise under AdamW does not actually shrink the update noise, and instead it enlarges the expected update by a factor $1/c$. Section \ref{subsec:update_noise} therefore fixes $v$, and AGN replaces it with an estimate of the second moment that the base algorithm's gradient would have (Section \ref{subsec:agn}).

\newpage
\section{Varying the update noise and the expected update in continuations}
\label{app:noise_details}

This appendix gives further details on the continuations of Section~\ref{subsec:update_noise}.

\subsection{The Noise$\times 1.5$ and Noise$\times 2$ Continuations}
\label{app:kappa}
In Table~\ref{tab:noise}(a), we design two continuations that change only the update-noise variance, without changing $\eta$ or $P$. They multiply each answer's advantage by $1+\delta z_{ij}$, with $z_{ij}=\pm1$ drawn at random for each answer. This adds $\delta\sum_{i,j}z_{ij}c_{ij}$ to the update, where $c_{ij}$ is what answer $j$ of prompt $i$ contributes to it. The added term has mean zero, and since the signs are independent, its variance is $\delta^2\sum_{i,j}\|c_{ij}\|^2$. The update-noise variance therefore grows by the factor $1+\delta^2\sum_{i,j}\|c_{ij}\|^2/V$, where $V$ is the update-noise variance without the factor. On an earlier training set for this model, $\sum_{i,j}\|c_{ij}\|^2/V$ was 1.154. Setting $1+1.154\,\delta^2$ to 1.5 and 2 gives $\delta=0.658$ and $0.931$.

\subsection{Measured update-noise variance in Table~\ref{tab:noise}}
\label{app:measured_noise}
The designed values hold at the start, where the continuations of a seed share the weights and $v$. As the weights move, the update-noise variance can change, so we also measure it. Table~\ref{tab:noise} gives the measured values in parentheses, next to the designed ones.

We measure the update-noise variance from the norm of the batch gradient $\hat g_t$ at each update. Appendix~\ref{app:snr} shows that this gradient is almost all noise: its expected part is at most 0.4\,\% of its squared norm. So $\eta^2\|\hat g_t\|^2$ measures the update-noise variance to within about 1\,\%. We average it over the updates read and the five seeds and divide by the reference's average. The norm is taken before the division by $\sqrt{v}$. A change of $P$ or $\eta$ scales the update noise by the same factor in every coordinate, so its ratio to the reference is the same before and after the division.

The measured update-noise variances are within 25\,\% of the designed ones, and the regression fits (Appendix~\ref{app:fits}) use the measured values.

\subsection{A short policy breakdown in one seed of one continuation}
\label{app:breakdown}
In seed 4 of the \cont{$\tfrac14$ prompts, half $\eta$} continuation, the training breaks down for a few updates and then recovers. The training reward falls from about 0.7 to 0.3 over updates 37 to 41, and over updates 42 to 55 it is back between 0.62 and 0.77. The check after update 40 falls inside this dip. Its validation accuracy is 40.0\,\% against 66.2\,\% at the checks before and after, so 172 questions are forgotten in the window that ends there and 171 move back up in the next. In its other eight windows this seed forgets about as much as the other four seeds.  We do not know what caused the temporary policy breakdown.

The seed's policy breakdown is not a length runaway, so Table~\ref{tab:noise} reads this seed in full. However, the breakdown strongly affects the forgetting above chance, the difference and the ratio to the reference of \cont{$\tfrac14$ prompts, half $\eta$} in Table~\ref{tab:noise}(b). Thus, we repeat the forgetting columns of Table~\ref{tab:noise} on the other four seeds in Table~\ref{tab:noise_four}.

\begin{table}[H]
\centering
\caption{Table~\ref{tab:noise} without seed 4, in every continuation (update-noise variance and forgetting columns). $^{\dagger}$Two of the four seeds enter a length runaway (at updates 147 and 171), read as in Table~\ref{tab:noise}.}
\label{tab:noise_four}
\small
\setlength{\tabcolsep}{5pt}
\begin{tabular}{lcccc}
\toprule
Continuation & Update-noise & Forgotten & Difference & Ratio to \\
 & variance & above chance & & reference \\
\midrule
\multicolumn{5}{l}{(a) \emph{Varying the update noise}} \\
Reference & 1 & 8.23 & -- & 1 \\
\cont{$4\times$ prompts} & $\tfrac14$ (0.19) & 1.29 & $-6.94$ $[-9.30, -4.57]$ & 0.16 \\
\cont{$\tfrac14$ prompts}$^{\dagger}$ & 4 (3.84) & 25.45 & $+17.57$ $[9.13, 26.01]$ & 3.09 \\
\cont{Noise $\times1.5$} & 1.5 (1.44) & 10.35 & $+2.12$ $[-2.14, 6.38]$ & 1.26 \\
\cont{Noise $\times2$} & 2 (2.18) & 15.34 & $+7.11$ $[4.15, 10.07]$ & 1.86 \\
\midrule
\multicolumn{5}{l}{(b) \emph{Varying the expected update}} \\
\cont{$\tfrac14$ prompts, half $\eta$} & 1 (0.99) & 8.28 & $+0.06$ $[-3.08, 3.20]$ & 1.01 \\
\cont{$4\times$ prompts, $2\eta$} & 1 (0.96) & 5.57 & $-2.66$ $[-5.35, 0.03]$ & 0.68 \\
\midrule
\multicolumn{5}{l}{(c) \emph{Varying both}} \\
\cont{Half $\eta$} & $\tfrac14$ (0.20) & 1.17 & $-7.06$ $[-9.40, -4.72]$ & 0.14 \\
\bottomrule
\end{tabular}
\end{table}

\subsection{Regression fits of Table~\ref{tab:noise}}
\label{app:fits}
We planned a regression in advance. Write $r_F$, $r_N$ and $r_E$ for the forgotten questions per window, the measured update-noise variance and the designed expected update, each relative to the reference.

The regression fits $\log r_F$ on $\log r_N$ and $\log r_E$ across the seven continuations of Table~\ref{tab:noise}(a) and (b). On the five seeds of Table~\ref{tab:noise}, the regression gives
\begin{equation}
r_F\approx r_N^{\,0.98}\,r_E^{\,-0.47},
\label{eq:law}
\end{equation}
and on the four seeds of Table~\ref{tab:noise_four}, a fit we added after seeing the results, it gives
\begin{equation}
r_F\approx r_N^{\,0.99}\,r_E^{\,-0.26},
\label{eq:law4}
\end{equation}
with 95\,\% intervals of $[0.85, 1.10]$ and $[-0.77, -0.17]$ for the five-seed exponents, and $[0.89, 1.09]$ and $[-0.50, -0.02]$ for the four-seed ones.

\cont{Half $\eta$} in Table~\ref{tab:noise}(c) was left out of the regression in advance as a test. The five-seed fit (Equation~\eqref{eq:law}) predicts 2.01 questions per window, but this is outside the spread of its seeds (1.13 $[0.72, 1.53]$). The four-seed fit (Equation~\eqref{eq:law4}), which leaves out the seed with the policy breakdown, predicts 1.69, inside the spread of its four seeds (1.17 $[0.59, 1.75]$).

In both fits, the update-noise exponent is close to 1. This suggests that the forgetting tracks the update-noise variance at the same expected update. The expected-update exponent nearly halves when the policy-breakdown seed is left out, so we do not read it as a consistent effect of the expected update on the forgetting.

\newpage
\section{AGN's gradient: the expected update and the gradient noise}
\label{app:energy}

In this appendix, we first establish two facts about a prompt's contribution to the gradient, and then use them to show four properties of AGN's gradient.
The first fact is exact. The second holds approximately.

\subsection{Facts}

\paragraph{A prompt's expected update is $w_q(n_q-1)\,\nabla p_q$.} 
Consider the \(q\)-th prompt $\mathbf q$ in the batch, which has $n$ answers. % and drop the index $q$.
Answer $i$ gets a reward $R_i$, 1 for a correct answer and 0 for a wrong one.
Denote $u_i:=\nabla\log\pi(\mathbf o_i\mid\mathbf q)$, the direction that makes answer $i$ more likely.
The prompt is thus updated on the gradient $g=\sum_{i\le n} w\,(R_i-\overline R)\,u_i$, where $\overline R$ is the mean reward of the $n$ answers, $R_i-\overline R$ is the group-centred reward of answer $i$, and $w$ is the weight ($w=1$ in the base algorithm and $w=(G-1)/(G_q-1)$ for AGN's undecided prompts).
The weight does not matter for decided prompts, whose centered rewards are all 0.

Averaged over all answers the policy could give, the gradient of the log-probability is zero: $\sum_{\mathbf o}\pi(\mathbf o\mid\mathbf q)\,\nabla\log\pi(\mathbf o\mid\mathbf q)=\sum_{\mathbf o}\nabla\pi(\mathbf o\mid\mathbf q)=\nabla\sum_{\mathbf o}\pi(\mathbf o\mid\mathbf q)=\nabla 1=0$.

Let $R(\mathbf o)$ be the reward for some answer $\mathbf o$.
Then, the prompt's pass rate is $p=\sum_{\mathbf o}\pi(\mathbf o\mid\mathbf q)\,R(\mathbf o)$.
The reward does not depend on $\theta$, so $\nabla p=\sum_{\mathbf o}R(\mathbf o)\,\nabla\pi(\mathbf o\mid\mathbf q)=\sum_{\mathbf o}\pi(\mathbf o\mid\mathbf q)\,R(\mathbf o)\,\nabla\log\pi(\mathbf o\mid\mathbf q)$.
Now, consider a random vector \(\mathbf{O}_i \sim \pi(\cdot | \mathbf{q})\) for the answer \(i\).
Then, by the law of the unconscious statistician, the last sum is \(\mathbb{E} [R_i\,u_i]\), where \(R_i:=R(\mathbf O_i)\).
So $\mathbb E[R_i\,u_i]=\nabla p$, the direction that makes the prompt solved more often.

Answer $i$'s term $(R_i-\overline R)\,u_i$ contains the other answers' rewards through the mean $\overline R=\frac1n\sum_{j\le n}R_j$.
Since all the answers are drawn independently, \(u_i\) is independent from \(R_j\) for all \(j \neq i\).
For independent random variables, the expectation of a product is the product of the expectations, so with $\mathbb E[u_i]=\mathbf{0}$,
\[
\mathbb E[R_j\,u_i]=\mathbb E[R_j]\,\mathbb E[u_i]=p\cdot \mathbf{0}=\mathbf{0} .
\]

The mean $\overline R$ also contains answer $i$'s own reward, with weight $\frac1n$. By the previous step this is the only part of $\overline R$ that is related to $u_i$, so
\[
\mathbb E[\overline R\,u_i]=\frac1n\,\mathbb E[R_i\,u_i]+\frac1n\sum_{j\neq i}\mathbb E[R_j\,u_i]=\frac1n\,\nabla p+\mathbf{0} .
\]
Subtracting this from $\mathbb E[R_i\,u_i]=\nabla p$ gives
\[
\mathbb E[(R_i-\overline R)\,u_i]=\Big(1-\frac1n\Big)\,\nabla p.
\]

The prompt's gradient is $g=\sum_{i\le n} w\,(R_i-\overline R)\,u_i$. The weight $w$ and the number of answers $n$ are fixed for the prompt, so $w$ comes out of the expectation, and each of the $n$ terms has the expectation above:
\[
\mathbb E[g]=w\sum_{i\le n}\mathbb E[(R_i-\overline R)\,u_i]=w\cdot n\Big(1-\frac1n\Big)\,\nabla p=w\,(n-1)\,\nabla p.
\]
Writing the index $q$ again,
\begin{equation}
\mathbb E[g_q]=w_q\,(n_q-1)\,\nabla p_q.
\label{eq:expected-update}
\end{equation}

\paragraph{The gradient-noise variance is the sum of squared advantages times a shared factor.}
Again, consider the \(q\)-th prompt $\mathbf q$ in the batch, which has $n$ answers.
The prompt's sample gradient is $g=\sum_{i\le n}\hat A_i\,u_i$, with advantages $\hat A_i=w\,(R_i-\overline R)$.
The gradient noise of $g_q$ is defined as its difference from its expected value (Appendix ~\ref{app:scaling_of_two_terms}), and here we evaluate the expected square norm of the gradient noise, \(\mathbb{E}[|| g_q - \mathbb{E}[g_q]||^2]\).
Notice that \(\mathbb{E}[|| g_q - \mathbb{E}[g_q]||^2] = \mathrm{tr}(\mathrm{Var}(g_q))\), where \(\mathrm{Var}(g_q)\) is the covariance matrix of random vector \(g_q\).
We therefore analyze \(\mathrm{tr}(\mathrm{Var}(g_q))\) instead of \(\mathbb{E}[|| g_q - \mathbb{E}[g_q]||^2]\).
% We measure the noise of $g_q$ by its variance with the rewards fixed, summed over its coordinates.
Fixing the rewards fixes the advantages. The $u_i$ still vary, since answers with the same reward may still be different.
Since all answers are drawn independently from $\pi(\cdot\mid\mathbf q)$, $\mathrm{Var}(u_i\mid R_i)$ is identical for all \(i\).
By leveraging the fact that \(R_i \in \{0, 1\}\), let us denote the squared norm of noise for right and wrong answers as $\kappa_+ := \mathrm{tr}(\mathrm{Var}(u_i | R_i = 1))$ and $\kappa_- := \mathrm{tr}(\mathrm{Var}(u_i | R_i = 0))$, respectively.
Since the answers are independent and scaling $u_i$ by $\hat A_i$ scales its variance by $\hat A_i^2$, we get
\begin{align*}
\mathrm{tr}(\mathrm{Var}(g_q\mid R_1,\dots,R_n))
&=\sum_{i\le n}\hat A_i^2\,\mathrm{tr}(\mathrm{Var}(u_i\mid R_i))
=\kappa_+\sum_{i:\,R_i=1}\hat A_i^2+\kappa_-\sum_{i:\,R_i=0}\hat A_i^2.
\end{align*}
A right answer has advantage $w(1-\overline R)$ and a wrong answer has $-w\overline R$ by definition. If we have \(n\) answers, then $n\overline R$ are right answers and $n(1-\overline R)$ are wrong answers. 
Adding the squared advantages of the right and the wrong answers gives
\[
\sum_{i\le n}\hat A_i^2
=n\overline R\cdot w^2(1-\overline R)^2+n(1-\overline R)\cdot w^2\overline R^2
=n\,w^2\,\overline R(1-\overline R)\big[(1-\overline R)+\overline R\big]
=n\,w^2\,\overline R(1-\overline R),
\]
so
\[
\sum_{i:\,R_i=1}\hat A_i^2=n\overline R\,w^2(1-\overline R)^2=(1-\overline R)\sum_{i\le n}\hat A_i^2,
\qquad
\sum_{i:\,R_i=0}\hat A_i^2=n(1-\overline R)\,w^2\overline R^2=\overline R\sum_{i\le n}\hat A_i^2 .
\]

Thus, we can further develop the squared norm of the gradient noise as
\begin{align*}
\mathrm{tr}(\mathrm{Var}(g_q\mid R_1,\dots,R_n))
&=\sum_{i\le n}\hat A_i^2\,\mathrm{tr}(\mathrm{Var}(u_i\mid R_i))
=\kappa_+\sum_{i:\,R_i=1}\hat A_i^2+\kappa_-\sum_{i:\,R_i=0}\hat A_i^2\\
&=\big[(1-\overline R)\,\kappa_++\overline R\,\kappa_-\big]\sum_{i\le n}\hat A_i^2
\approx\kappa\sum_{i\le n}\hat A_i^2,
\qquad\kappa=(1-p)\,\kappa_++p\,\kappa_- ,
\end{align*}
where $1-\overline R \approx 1- p$ and $\overline R \approx p$ on average.

The factor $\kappa$ depends on the prompt and the policy, and not on how many answers the prompt gets or how they are weighted. Thus, $\kappa$ is the same under AGN and under the base algorithm.

It depends on the prompt and the policy. It does not depend on how many answers the prompt gets or how they are weighted, so it is the same under AGN and under the base algorithm. An update uses a batch of prompts, and the batch gradient is the sum of their gradients, $\hat g=\sum_q g_q$. The prompts and their answers are drawn independently, so the variance of this sum is the sum of the prompts' variances:
\begin{equation}
\mathrm{tr}(\mathrm{Var}(\hat g\mid\mathbf R))\approx\sum_q\kappa_q\sum_{i\le n_q}\hat A_{q,i}^2 ,
\label{eq:noise-batch}
\end{equation}
where $\mathbf R$ is the list of all rewards in the batch.

The sum of squared advantages still depends on the rewards. Its average over them is $w^2(n-1)\,p(1-p)$, because the sample variance $\frac{1}{n-1}\sum_{i\le n}(R_i-\overline R)^2$ averages to the reward variance $p(1-p)$ (Bessel's correction). With the index $q$ written again, a prompt's gradient-noise variance averages about
\begin{equation}
\kappa_q\,w_q^2\,(n_q-1)\,p_q(1-p_q).
\label{eq:noise-variance}
\end{equation}

\subsection{Properties}

\paragraph{An undecided prompt keeps its expected update.}
We compare AGN with the base algorithm on one update from the same weights, so the pass rate $p_q$ and its gradient $\nabla p_q$ are the same for both.
By Equation~\eqref{eq:expected-update}, the base algorithm ($w_q=1$, $n_q=G$) gives a prompt the expected update $(G-1)\,\nabla p_q$.
Under AGN an undecided prompt has $n_q=G_q$ answers and the weight $w_q=\frac{G-1}{G_q-1}$, so its expected update is $\frac{G-1}{G_q-1}(G_q-1)\,\nabla p_q=(G-1)\,\nabla p_q$, the same as under the base algorithm.

\paragraph{AGN has less gradient noise.}
By Equation~\eqref{eq:noise-variance}, a prompt's gradient-noise variance averages about $\kappa_q\,w_q^2\,(n_q-1)\,p_q(1-p_q)$.
The factor $\kappa_q$ and the pass rate $p_q$ are the same under AGN and under the base algorithm, so only $w_q^2\,(n_q-1)$ differs.
The term $w_q^2\,(n_q-1)$ is, for the two algorithms,
\begin{align*}
\text{base algorithm } (w_q=1,\ n_q=G):&\qquad 1^2\cdot(G-1)=G-1,\\
\text{AGN } \Big(w_q=\tfrac{G-1}{G_q-1},\ n_q=G_q\Big):&\qquad \Big(\frac{G-1}{G_q-1}\Big)^2(G_q-1)=\frac{(G-1)^2}{G_q-1}.
\end{align*}
The AGN term is the base term times $\frac{G-1}{G_q-1}$.
A prompt that the screen stops adds no gradient noise, so AGN's gradient-noise variance on any prompt is at most $\frac{G-1}{G_q-1}$ of the base algorithm's. For example, at $G=8$ and $G_q=20$, the AGN's gradient keeps $7/19\approx 0.37$ of the base algorithm's gradient-noise variance. This analysis agrees with Appendix~\ref{app:scaling_of_two_terms} which argued that  the answer part of the gradient noise shrinks as the number of answers grows.

\paragraph{The screen loses part of the expected update.}
We fix one prompt with pass rate $p$ and drop the index $q$. Under AGN the prompt first gets $s=4$ answers, its screen. If the screen is mixed (some answers right and some wrong), the prompt gets its $G_q$ answers. If the screen agrees (all four right or all four wrong), the prompt is stopped: it gets no further answers and no update, even when its full group of $G_q$ answers would have been mixed. This happens with chance $p^4+(1-p)^4$, which is 12.5\% at $p=1/2$ and 59\% at $p=1/8$.
The share of the expected update that is lost is smaller than this chance. A stopped group has four answers that agree, so its full group would on average have been less evenly mixed than a typical group at the same pass rate, and it would have contributed less.
To compute the share lost, fix the rewards. The answers are independent, so each $u_i$ depends only on its own reward.
Since $R_i$ is 1 for a right answer and 0 for a wrong one, $R_i\,u_i$ equals $u_i$ when answer $i$ is right and 0 otherwise. Its average is the chance of being right times the average $u_i$ of a right answer, and by Fact~1 this average is $\nabla p$:
\[
\nabla p=\mathbb E[R_i\,u_i]=p\,\mathbb E[u_i\mid R_i=1],
\qquad\text{so}\qquad
\mathbb E[u_i\mid R_i=1]=\frac{\nabla p}{p}.
\]
Since $\mathbb E[u_i]=0$ (Fact~1), the right and wrong answers balance:
\[
p\cdot\frac{\nabla p}{p}+(1-p)\,\mathbb E[u_i\mid R_i=0]=0,
\qquad\text{so}\qquad
\mathbb E[u_i\mid R_i=0]=-\frac{\nabla p}{1-p}.
\]
Both cases are $\mathbb E[u_i\mid R_i]=\frac{R_i-p}{p(1-p)}\,\nabla p$.
So a group of $G_q$ answers with $k$ right has the expected update
\[
\mathbb E[g_q\mid R_1,\dots,R_{G_q}]
=w\sum_{i\le G_q}(R_i-\overline R)\,\mathbb E[u_i\mid R_i]
=\frac{w}{p(1-p)}\sum_{i\le G_q}(R_i-\overline R)(R_i-p)\,\nabla p
=\frac{w}{p(1-p)}\,\frac{k(G_q-k)}{G_q}\,\nabla p .
\]
The last step uses $\sum_i(R_i-\overline R)(R_i-p)=\sum_i(R_i-\overline R)^2$, since $\sum_i(R_i-\overline R)(\overline R-p)=0$, and, as in Fact~2, $\sum_i(R_i-\overline R)^2=k(G_q-k)/G_q$.
So a group's expected update is $k(G_q-k)$ times a number that is the same for all groups of this prompt. An evenly mixed group contributes most, and a group that is all right or all wrong contributes nothing.
The share lost is
\[
\frac{\mathbb E\big[k(G_q-k)\,\mathbf 1[\text{the screen agrees}]\big]}{\mathbb E\big[k(G_q-k)\big]},
\]
where the indicator is 1 if the screen agrees and 0 otherwise. Both expectations are over the rewards of this one prompt's $G_q$ answers. The bottom is proportional to the prompt's expected update if it always got its $G_q$ answers. By the first property this is the base algorithm's expected update. The top is the part of it that comes from the stopped groups. It is not a conditional expectation. Enumerating all reward outcomes at $G_q=20$, the share lost is 12\% at $p=1/2$ and 48\% at $p=1/8$ or $7/8$, against a chance of stopping of 12.5\% and 59\%. So AGN keeps 88\% and 52\% of the base algorithm's expected update.

\paragraph{AGN approximates the base algorithm's second moment with the aggregate gradient-noise variance ratio.}
We first show that, at one update, the ratio of the two sums of squared advantages is the ratio of the two gradient-noise variances. This needs one assumption: the factor $\kappa_q$ is the same $\kappa$ for all prompts.
Equation~\eqref{eq:noise-batch} then gives
\[
\mathrm{tr}(\mathrm{Var}(\hat g\mid\mathbf R))\approx\kappa\sum_q\sum_{i\le n_q}\hat A_{q,i}^2=\kappa\,S_t
\]
where \(S_t := \sum_q\sum_{i\le n_q}\hat A_{q,i}^2\).
Both algorithms take their gradients at the same weights, so $\kappa$ is the same for both and cancels:
\begin{equation}
\frac{\mathrm{tr}(\mathrm{Var}(\hat g^{\mathrm{AGN}}\mid\mathbf R))}{\mathrm{tr}(\mathrm{Var}(\hat g^{\mathrm{base}}\mid\mathbf R))}
\approx\frac{\sum_q\sum_{i\le G_q}(\hat A^{\mathrm{AGN}}_{q,i})^2}{\sum_q\sum_{i\le G}(\hat A^{\mathrm{base}}_{q,i})^2}
=\frac{S^{\mathrm{AGN}}_t}{S^{\mathrm{base}}_t}.
\label{eq:var-ratio}
\end{equation}
So AGN can measure its cut in gradient noise at each update from the advantages alone, without the base algorithm's gradient.

AGN uses this ratio to approximate the base algorithm's second moment. AdamW's second moment $v$ is a moving average of the squared gradient at rate $\beta_2$, and after the plateau the gradient noise dominates it (Appendix~\ref{app:snr}). AGN therefore averages its two sums at the same rate and multiplies its own second moment by $E^{\mathrm{base}}_t/E^{\mathrm{AGN}}_t$ (Equation~\ref{eq:vbase}). Both averages run from the first update, so the correction is 1 until $\tau$ and then grows at the rate at which AdamW forgets. In AGN's runs under Dr.~GRPO on Qwen3-0.6B, $\hat v_t^{\mathrm{base}}$ is about 2.1 times $\hat v_t$ by step 300 (mean of five seeds).
This is an estimate of the base algorithm's second moment, not an identity. It rescales every entry of $v$ by one number, and it assumes that the factor $\kappa$ is the same for all prompts and stays the same over the averaged updates. The factor is hard to measure, but what it implies, a gradient-noise variance ratio of $S^{\mathrm{AGN}}/S^{\mathrm{base}}$, is not. At step 200 the measured ratio is close to $S^{\mathrm{AGN}}/S^{\mathrm{base}}$ in all three settings (Figure~\ref{fig:agn_direction}). Along the runs it is 0.24, 0.22 and 0.35 of the unchanged run's, against 0.28, 0.24 and 0.35 from the sums (Appendix~\ref{app:matched_cut}).

\newpage
\section{AGN implementation details}
\label{app:agn_implementation}

\subsection{Lazy implementation}
\label{app:agn_lazy}

Our experiments emulate AGN's two-round sampling using a lazy implementation that generates all candidate answers in a single round.
After the switch, we generate 32 answers per prompt in advance and use only the answers selected by AGN, with $G_q$ capped at 32.
Before applying the cap, we distribute any integer remainder left by Equation~\eqref{eq:gq} one answer at a time to undecided prompts in batch order.
After masking and normalization adjustments, unselected answers affect neither the update nor its second-moment correction.
Under independent sampling, a two-round implementation with the same allocation rule, cap, and normalization would produce the same distribution of updates while generating at most $B=PG$ answers per update.

\subsection{AGN on PPO and DAPO}
\label{app:ppo_dapo}

AGN extends directly to PPO and DAPO.
The plateau detector is the same.
Each run follows the base algorithm until the detector fires and then switches to the AGN version of that algorithm.
Both also need the second-moment correction, which is the same as under Dr.~GRPO.

\paragraph{PPO.}
PPO's advantages come from a learned critic and are not centred within a group.
So a decided prompt still has non-zero advantages, and AGN drops it from the actor's loss.
Without a group mean, $n$ answers carry $n$ times the expected contribution of one answer, so an undecided prompt's advantages are weighted by $G/G_q$ rather than $(G-1)/(G_q-1)$.
The critic keeps its own AdamW at a constant learning rate of $10^{-5}$, and AGN's correction does not change it.
\providecommand{\new}[1]{\textcolor{blue}{#1}}

\begin{algorithm}[H]
\caption{PPO with AGN. Each pass of the loop is one update. Blue marks what AGN adds: the switch step $\tau$, the group sizes $G_q$ with their weight, and the second moment $\hat v^{\mathrm{base}}_t$. Decided prompts leave the actor loss but still train the critic.}
\label{alg:agn-ppo}
\renewcommand{\algorithmicrequire}{\textbf{Input:}}
\footnotesize
\begin{algorithmic}[1]
\REQUIRE initial weights $\theta_1$ of the policy $\pi_\theta$, critic $V_\phi$, training prompts, reward $R$, number of updates $T$, prompts per update $P$, group size $G$, learning rate $\eta$, AdamW rates $\beta_1$ and $\beta_2$\new{, screen size $s$, window $w$, threshold $\rho$, smoothing weight $\alpha$}
\STATE $m_0\gets 0$,\ \ $v_0\gets 0$,\ \ \new{$E^{\mathrm{AGN}}_0\gets 0$},\ \ \new{$E^{\mathrm{base}}_0\gets 0$},\ \ \new{$\tau\gets\infty$}
\FOR{$t=1$ {\bfseries to} $T$}
\STATE Draw $P$ training prompts and set $\theta_{\mathrm{old}}\gets\theta_t$
\IF{$t\le\tau$}
\STATE $\forall$ prompt $\mathbf{q}$: $G_q\gets G$, and $\forall$ answer $i\le G$: sample $\mathbf{o}_{q,i}\sim\pi_{\theta_{\mathrm{old}}}(\cdot\mid\mathbf{q})$
\ELSE
\STATE \new{Screen: $\forall$ prompt $\mathbf{q}$, $\forall$ answer $i\le s$: sample $\mathbf{o}_{q,i}$}
\STATE \new{$\mathcal{D}\gets$ the prompts whose $s$ answers agree, $\mathcal{U}\gets$ the other prompts}
\STATE \new{$\forall$ prompt $\mathbf{q}\in\mathcal{D}$: $G_q\gets s$;\ \ $\forall$ prompt $\mathbf{q}\in\mathcal{U}$: $G_q\gets G+\big\lfloor (G-s)\,\lvert\mathcal{D}\rvert/\lvert\mathcal{U}\rvert\big\rfloor$}
\STATE \new{$\forall$ prompt $\mathbf{q}\in\mathcal{U}$, $\forall$ answer $s<i\le G_q$: sample $\mathbf{o}_{q,i}$}
\ENDIF
\STATE $\tilde A_{q,i,k}\gets\big(R(\mathbf{q},\mathbf{o}_{q,i})-V_\phi(\mathbf{q},\mathbf{o}_{q,i,\le k})-\mu\big)/\sigma$\ \ $\forall$ prompt $\mathbf{q}$, $\forall$ answer $i\le G_q$, $\forall$ token $k$
\STATE $\hat A_{q,i,k}\gets\new{0}$ \new{if $t>\tau$ and $\mathbf{q}\in\mathcal{D}$, else} $\new{\frac{G}{G_q}}\,\tilde A_{q,i,k}$
\STATE $\mathcal{J}(\theta)\gets\frac{1}{PG}\sum_{q}\sum_{i=1}^{\new{G_q}}\sum_{k=1}^{|\mathbf{o}_{q,i}|}\min\!\big[\,r_{q,i,k}(\theta)\,\hat A_{q,i,k},\ \operatorname{clip}\big(r_{q,i,k}(\theta),\,1-\epsilon,\,1+\epsilon\big)\,\hat A_{q,i,k}\big]$
\STATE $\hat g_t\gets-\nabla_\theta\,\mathcal{J}(\theta)$ at $\theta=\theta_t$
\STATE $m_t\gets\beta_1 m_{t-1}+(1-\beta_1)\,\hat g_t$,\ \ $\hat m_t\gets m_t/(1-\beta_1^{\,t})$
\STATE $v_t\gets\beta_2 v_{t-1}+(1-\beta_2)\,\hat g_t^{\,2}$,\ \ $\hat v_t\gets v_t/(1-\beta_2^{\,t})$
\STATE \new{$S^{\mathrm{AGN}}_t\gets\sum_{q}\sum_{i\le G_q}\sum_{k}\hat A_{q,i,k}^{2}$}
\STATE \new{$\hat S^{\mathrm{base}}_t\gets\sum_{q}\sum_{i\le G}\sum_{k}\tilde A_{q,i,k}^{2}$ if $t\le\tau$, else $\frac{G}{s}\sum_{q}\sum_{i\le s}\sum_{k}\tilde A_{q,i,k}^{2}$}
\STATE \new{$E^{\mathrm{AGN}}_t\gets\beta_2 E^{\mathrm{AGN}}_{t-1}+(1-\beta_2)\,S^{\mathrm{AGN}}_t$}
\STATE \new{$E^{\mathrm{base}}_t\gets\beta_2 E^{\mathrm{base}}_{t-1}+(1-\beta_2)\,\hat S^{\mathrm{base}}_t$}
\STATE \new{$\hat v^{\mathrm{base}}_t\gets\hat v_t\,E^{\mathrm{base}}_t\big/E^{\mathrm{AGN}}_t$}
\STATE $\theta_{t+1}\gets\theta_t-\eta\,\hat m_t\big/\sqrt{\new{\hat v^{\mathrm{base}}_t}}$
\STATE $\mathcal{L}_V(\phi)\gets\frac{1}{\sum_q G_q}\sum_{q}\sum_{i=1}^{\new{G_q}}\sum_{k=1}^{|\mathbf{o}_{q,i}|}\big(V_\phi(\mathbf{q},\mathbf{o}_{q,i,\le k})-R(\mathbf{q},\mathbf{o}_{q,i})\big)^{2}$, and update $\phi$ by the critic's own AdamW step on $\mathcal{L}_V$
\STATE \new{$H_t\gets$ mean per-token entropy of the update's answers,\ \ $\bar H_t\gets(1-\alpha)\,\bar H_{t-1}+\alpha H_t$}
\IF{\new{$\tau=\infty$ and $t>w$ and $\bar H_{t-w}-\bar H_t<\rho\,(H_0-\bar H_t)$}}
\STATE \new{$\tau\gets t$} \COMMENT{\new{AGN acts from update $t+1$}}
\ENDIF
\ENDFOR
\end{algorithmic}
\vspace{2pt}
\par\noindent\begin{minipage}{\linewidth}\scriptsize
$V_\phi$ is the critic, and $\mathbf{o}_{q,i,\le k}$ the first $k$ tokens of answer $\mathbf{o}_{q,i}$.
With GAE~\citep{schulman2015high} at $\gamma=\lambda=1$, the advantage at a token is the reward minus the value there.
$\mu$ and $\sigma$ are the mean and standard deviation of $R-V_\phi$ over the batch's response tokens (verl's whitening), after the switch over the screens' tokens.
As in Algorithm~\ref{alg:agn}, the losses are divided by the number of answers, not of tokens (Dr.~GRPO's aggregation, used in both PPO runs).
PPO subtracts no group mean, so the weight is $G/G_q$ and a decided prompt still has non-zero advantages.
AGN sets them to zero in the actor objective, so $S^{\mathrm{AGN}}_t$ is the sum over $\mathcal{U}$, and the prompt's $s$ screen answers stay in $\mathcal{L}_V$.
$\hat S^{\mathrm{base}}_t$ estimates the sum of PPO's own squared advantages, without AGN's weight, over $G$ answers of every prompt, decided ones included.
One answer's squared advantages do not depend on the others, so after the switch it is $G/s$ times the screen's sum.
$\hat m_t$ and $\hat v_t$ are the actor's bias-corrected AdamW moments, and the critic's AdamW is unchanged.
$\hat v^{\mathrm{base}}_t$ estimates the second moment that PPO's gradient would have.
Up to step $\new{\tau}$: $G_q=G$ and $\hat v^{\mathrm{base}}_t=\hat v_t$, i.e.\ PPO.
$r_{q,i,k}$, $\epsilon$, $\mathcal{D}$, $\mathcal{U}$, $H_t$, $\bar H_t$ and $H_0$ are as in Algorithm~\ref{alg:agn}.
\end{minipage}
\end{algorithm}

\paragraph{DAPO.}
DAPO's dynamic sampling and AGN's screen both find decided prompts, but they use them differently.
DAPO draws all $G = 8$ answers of a prompt, drops the prompt if they all agree, and draws new prompts until its batch holds 64 undecided ones.
AGN screens each of the batch's 64 prompts with $s = 4$ answers and gives the $G - s$ answers it saves on a decided prompt to the undecided prompts of the same batch.
So AGN keeps the budget of 512 answers per update, while the unchanged DAPO run drew about 256 prompts and 2,050 answers per update after the switch (Section~\ref{subsec:agn_results}).
After the switch AGN replaces only the dynamic sampling.
The standard-deviation normalization, the clip-higher bounds 0.2 and 0.28, the token-mean loss and the soft overlong penalty stay.
The base sum $S^{\mathrm{base}}_t$ is DAPO's sum over its filled batch, so under DAPO the ratio $b_t$ is taken against a batch of 64 undecided prompts.
\providecommand{\new}[1]{\textcolor{blue}{#1}}

\begin{algorithm}[H]
\caption{DAPO with AGN. Each pass of the loop is one update. Blue marks what AGN adds: the switch step $\tau$, the group sizes $G_q$ with their weight, and the second moment $\hat v^{\mathrm{base}}_t$.}
\label{alg:agn-dapo}
\renewcommand{\algorithmicrequire}{\textbf{Input:}}
\footnotesize
\begin{algorithmic}[1]
\REQUIRE initial weights $\theta_1$ of the policy $\pi_\theta$, training prompts, reward $R$, length penalty $R_{\mathrm{len}}$, number of updates $T$, prompts per update $P$, group size $G$, learning rate $\eta$, AdamW rates $\beta_1$ and $\beta_2$\new{, screen size $s$, window $w$, threshold $\rho$, smoothing weight $\alpha$}
\STATE $m_0\gets 0$,\ \ $v_0\gets 0$,\ \ \new{$E^{\mathrm{AGN}}_0\gets 0$},\ \ \new{$E^{\mathrm{base}}_0\gets 0$},\ \ \new{$\tau\gets\infty$}
\FOR{$t=1$ {\bfseries to} $T$}
\STATE Draw $P$ training prompts and set $\theta_{\mathrm{old}}\gets\theta_t$
\IF{$t\le\tau$}
\STATE $\forall$ prompt $\mathbf{q}$: $G_q\gets G$, and $\forall$ answer $i\le G$: sample $\mathbf{o}_{q,i}\sim\pi_{\theta_{\mathrm{old}}}(\cdot\mid\mathbf{q})$
\STATE Dynamic sampling: draw further prompts, each with $G$ answers, until $P$ prompts are mixed, and keep these $P$ prompts
\ELSE
\STATE \new{Screen: $\forall$ prompt $\mathbf{q}$, $\forall$ answer $i\le s$: sample $\mathbf{o}_{q,i}$}
\STATE \new{$\mathcal{D}\gets$ the prompts whose $s$ answers agree, $\mathcal{U}\gets$ the other prompts}
\STATE \new{$\forall$ prompt $\mathbf{q}\in\mathcal{D}$: $G_q\gets s$;\ \ $\forall$ prompt $\mathbf{q}\in\mathcal{U}$: $G_q\gets G+\big\lfloor (G-s)\,\lvert\mathcal{D}\rvert/\lvert\mathcal{U}\rvert\big\rfloor$}
\STATE \new{$\forall$ prompt $\mathbf{q}\in\mathcal{U}$, $\forall$ answer $s<i\le G_q$: sample $\mathbf{o}_{q,i}$}
\ENDIF
\STATE $\hat A_{q,i}\gets\new{0}$ \new{if $t>\tau$ and $\mathbf{q}\in\mathcal{D}$, else} $\new{\frac{G-1}{G_q-1}}\big(\tilde R(\mathbf{q},\mathbf{o}_{q,i})-\overline{\tilde R}_{\mathbf q}\big)\big/\mathrm{std}_{j\le \new{G_q}}\,\tilde R(\mathbf{q},\mathbf{o}_{q,j})$\ \ $\forall$ prompt $\mathbf{q}$, $\forall$ answer $i\le G_q$
\STATE $\mathcal{J}(\theta)\gets\frac{1}{N_{\mathrm{tok}}}\sum_{q}\sum_{i=1}^{\new{G_q}}\sum_{k=1}^{|\mathbf{o}_{q,i}|}\min\!\big[\,r_{q,i,k}(\theta)\,\hat A_{q,i},\ \operatorname{clip}\big(r_{q,i,k}(\theta),\,1-\epsilon_{\mathrm{lo}},\,1+\epsilon_{\mathrm{hi}}\big)\,\hat A_{q,i}\big]$
\STATE $\hat g_t\gets-\nabla_\theta\,\mathcal{J}(\theta)$ at $\theta=\theta_t$
\STATE $m_t\gets\beta_1 m_{t-1}+(1-\beta_1)\,\hat g_t$,\ \ $\hat m_t\gets m_t/(1-\beta_1^{\,t})$
\STATE $v_t\gets\beta_2 v_{t-1}+(1-\beta_2)\,\hat g_t^{\,2}$,\ \ $\hat v_t\gets v_t/(1-\beta_2^{\,t})$
\STATE \new{$S^{\mathrm{AGN}}_t\gets\sum_{q}\sum_{i\le G_q}\hat A_{q,i}^{2}$}
\STATE \new{$S^{\mathrm{base}}_t\gets P(G-1)$}
\STATE \new{$E^{\mathrm{AGN}}_t\gets\beta_2 E^{\mathrm{AGN}}_{t-1}+(1-\beta_2)\,S^{\mathrm{AGN}}_t$}
\STATE \new{$E^{\mathrm{base}}_t\gets\beta_2 E^{\mathrm{base}}_{t-1}+(1-\beta_2)\,S^{\mathrm{base}}_t$}
\STATE \new{$\hat v^{\mathrm{base}}_t\gets\hat v_t\,E^{\mathrm{base}}_t\big/E^{\mathrm{AGN}}_t$}
\STATE $\theta_{t+1}\gets\theta_t-\eta\,\hat m_t\big/\sqrt{\new{\hat v^{\mathrm{base}}_t}}$
\STATE \new{$H_t\gets$ mean per-token entropy of the update's answers,\ \ $\bar H_t\gets(1-\alpha)\,\bar H_{t-1}+\alpha H_t$}
\IF{\new{$\tau=\infty$ and $t>w$ and $\bar H_{t-w}-\bar H_t<\rho\,(H_0-\bar H_t)$}}
\STATE \new{$\tau\gets t$} \COMMENT{\new{AGN acts from update $t+1$}}
\ENDIF
\ENDFOR
\end{algorithmic}
\vspace{2pt}
\par\noindent\begin{minipage}{\linewidth}\scriptsize
$\tilde R=R+R_{\mathrm{len}}$ is the shaped score, with $R_{\mathrm{len}}$ DAPO's soft overlong penalty, so a correct answer near the length limit scores below 1 and a wrong one below 0.
An answer counts as right when $\tilde R>0$, and answers agree when all or none of them are right. A prompt is mixed when its $G$ shaped scores are not all equal, as in DAPO's filter.
$\overline{\tilde R}_{\mathbf q}$ and $\mathrm{std}_{j\le G_q}$ are the mean and the standard deviation of the shaped scores of the $G_q$ answers of prompt $\mathbf{q}$.
$N_{\mathrm{tok}}$ is the number of response tokens in the batch (DAPO's token-level loss). After the switch it is $G/s$ times the screens' tokens, the expected number of tokens of $G$ answers of every prompt. $\epsilon_{\mathrm{lo}}<\epsilon_{\mathrm{hi}}$ are DAPO's clip-higher bounds.
Dynamic sampling draws new prompts until every group is mixed.
DAPO uses it up to $\tau$, and the screen and pool replace it after.
From $\tau+1$ the screen and pool replace it, no new prompts are drawn, and an update samples at most $PG$ answers, DAPO's least generation.
A decided prompt's shaped scores can still differ through $R_{\mathrm{len}}$, so AGN sets its advantages to zero, and $S^{\mathrm{AGN}}_t$ is the sum over $\mathcal{U}$.
The standard-deviation normalization is kept, and with it the weight $(G-1)/(G_q-1)$ keeps each prompt's expected update at the $G$-answer rule's only approximately.
$S^{\mathrm{base}}_t$ is the sum for the batch DAPO itself would train on, $P$ mixed groups of $G$ answers, each of whose squared normalized advantages sum to $G-1$.
$\hat v^{\mathrm{base}}_t$ estimates the second moment that DAPO's gradient would have.
Up to step $\new{\tau}$: $G_q=G$ and $\hat v^{\mathrm{base}}_t=\hat v_t$, i.e.\ DAPO.
$\hat m_t$, $\hat v_t$, $r_{q,i,k}$, $\mathcal{D}$, $\mathcal{U}$, $H_t$, $\bar H_t$ and $H_0$ are as in Algorithm~\ref{alg:agn}.
\end{minipage}
\end{algorithm}

\newpage
\section{Matched cut}
\label{app:matched_cut}

\paragraph{Definition.} As we stated in Section~\ref{subsec:design_principle}, a learning-rate cut lowers the update-noise variance but also cuts the expected update.
AGN reduces the update-noise variance and keeps the expected update.
In order to compare AGN fairly with a learning-rate cut, we introduce the \emph{matched cut}.
The matched cut cuts the update-noise variance as much as AGN does, but through the learning rate $\eta$.
It switches on at the same step $\tau$ as AGN's run of the same seed.
The matched cut algorithm is given in Algorithm~\ref{alg:matched}.

At each update $t$ after the switch, AGN logs the ratio $b_t = S^{\mathrm{AGN}}_t / S^{\mathrm{base}}_t$ (Equation~\eqref{eq:sums}).
It gives AGN's update-noise variance as a fraction of the base algorithm's at that update (Appendix~\ref{app:energy}).
The matched cut reads $b_t$ from AGN's log and sets its learning rate to $\eta\sqrt{b_t}$.
The update-noise variance scales with $\eta^2$, so by this ratio the matched cut has AGN's update-noise variance at every update.
The expected update scales with $\eta$, so the matched cut's expected update is multiplied by $\sqrt{b_t}$, while AGN keeps the base algorithm's.
Measured directly from the gradient norm along each run, the matched cut's update-noise variance is below AGN's: 0.21, 0.20 and 0.30 of the unchanged run's on Qwen3-0.6B, Qwen3-1.7B and Llama-3.2-1B-Instruct, against 0.24, 0.22 and 0.35.

\paragraph{The matched cut is idealized.}
The matched cut uses privileged information: at every update it takes AGN's logged ratio $b_t$, which is known only after AGN's run.
In this work it serves as a reference: the learning-rate cut that AGN is compared with at the same update-noise variance by the ratio $b_t$.
It could be used as a method only if $b_t$ were known in advance.

\paragraph{Questions learned and forgotten by step 300.}
Section~\ref{subsec:agn_results} showed that AGN and the matched cut are not separated in accuracy.
Accuracy shows only the net change, so it can hide a difference in what each run learned.
We therefore count the questions each run learned and forgot by step 300 (Table~\ref{tab:learned_by_300}), with the rules of Section~\ref{sec:measurement}.
We compare each question at two checks: the last check before the runs of a seed split, and step 300.
A question is learned if it is solved at step 300 and has at least 9 more right answers out of 32 than at the first check.
It is forgotten if it was solved at the first check and has at least 9 fewer right answers at step 300.
A question solved at both checks, or at neither, is never counted. Table~\ref{tab:agn_vs_cut} gives the differences between AGN and the matched cut, with their intervals (Section~\ref{subsec:agn_results}).
\begin{table}[H]
\caption{Questions learned and forgotten by step 300, beyond chance, out of 500 questions (mean of five seeds). A dash marks a run that was not made.}
\label{tab:learned_by_300}
\vskip 0.1in
\centering
\footnotesize
\setlength{\tabcolsep}{4pt}
\begin{tabular}{@{}llcccccc@{}}
\toprule
 & & \multicolumn{3}{c}{Learned by 300} & \multicolumn{3}{c}{Forgotten by 300} \\
\cmidrule(lr){3-5}\cmidrule(l){6-8}
Algorithm & Model & Unchanged & AGN & Matched cut & Unchanged & AGN & Matched cut \\
\midrule
Dr.~GRPO & Qwen3-0.6B & 22.59 & 21.24 & 15.85 & 14.79 & 5.64 & 4.25 \\
 & Qwen3-1.7B & 14.85 & 13.27 & 7.87 & 6.45 & 2.47 & 2.27 \\
 & Llama-3.2-1B & 20.55 & 17.75 & 20.11 & 19.15 & 5.55 & 6.11 \\
PPO & Qwen3-0.6B & 20.28 & 23.65 & -- & 17.48 & 8.45 & -- \\
DAPO & Qwen3-0.6B & 30.41 & 17.64 & -- & 14.61 & 4.84 & -- \\
\bottomrule
\end{tabular}
\end{table}

\providecommand{\new}[1]{\textcolor{blue}{#1}}
\providecommand{\mcut}[1]{\textcolor{green!45!black}{#1}}

\begin{algorithm}[H]
\caption{The complete matched-cut procedure in one algorithm.
The first loop is AGN's run (Algorithm~\ref{alg:agn}), and the second loop is the matched cut, which restarts from AGN's state at the switch step $\tau$. Each pass of a loop is one update. Black is Dr.~GRPO, blue marks what AGN adds, and green marks what the matched cut adds.}
\label{alg:matched}
\renewcommand{\algorithmicrequire}{\textbf{Input:}}
\footnotesize
\begin{algorithmic}[1]
\REQUIRE initial weights $\theta_1$ of the policy $\pi_\theta$, training prompts, reward $R$, number of updates $T$, prompts per update $P$, group size $G$, learning rate $\eta$, AdamW rates $\beta_1$ and $\beta_2$\new{, screen size $s$, window $w$, threshold $\rho$, smoothing weight $\alpha$}
\STATE $m_0\gets 0$,\ \ $v_0\gets 0$,\ \ \new{$E^{\mathrm{AGN}}_0\gets 0$},\ \ \new{$E^{\mathrm{base}}_0\gets 0$},\ \ \new{$\tau\gets\infty$}
\FOR[\new{AGN's run}]{$t=1$ {\bfseries to} $T$}
\STATE Draw $P$ training prompts and set $\theta_{\mathrm{old}}\gets\theta_t$
\IF{$t\le\tau$}
\STATE $\forall$ prompt $\mathbf{q}$: $G_q\gets G$, and $\forall$ answer $i\le G$: sample $\mathbf{o}_{q,i}\sim\pi_{\theta_{\mathrm{old}}}(\cdot\mid\mathbf{q})$
\ELSE
\STATE \new{Screen: $\forall$ prompt $\mathbf{q}$, $\forall$ answer $i\le s$: sample $\mathbf{o}_{q,i}$}
\STATE \new{$\mathcal{D}\gets$ the prompts whose $s$ answers agree, $\mathcal{U}\gets$ the other prompts}
\STATE \new{$\forall$ prompt $\mathbf{q}\in\mathcal{D}$: $G_q\gets s$;\ \ $\forall$ prompt $\mathbf{q}\in\mathcal{U}$: $G_q\gets G+\big\lfloor (G-s)\,\lvert\mathcal{D}\rvert/\lvert\mathcal{U}\rvert\big\rfloor$}
\STATE \new{$\forall$ prompt $\mathbf{q}\in\mathcal{U}$, $\forall$ answer $s<i\le G_q$: sample $\mathbf{o}_{q,i}$}
\ENDIF
\STATE $\hat A_{q,i}\gets\new{\frac{G-1}{G_q-1}}\big(R(\mathbf{q},\mathbf{o}_{q,i})-\overline{R}_{\mathbf q}\big)$\ \ $\forall$ prompt $\mathbf{q}$, $\forall$ answer $i\le G_q$
\STATE $\mathcal{J}_{\mathbf{q}}(\theta)\gets\frac{1}{G}\sum_{i=1}^{\new{G_q}}\sum_{k=1}^{|\mathbf{o}_{q,i}|}\min\!\big[\,r_{q,i,k}(\theta)\,\hat A_{q,i},\ \operatorname{clip}\big(r_{q,i,k}(\theta),\,1-\epsilon,\,1+\epsilon\big)\,\hat A_{q,i}\big]$\ \ $\forall$ prompt $\mathbf{q}$
\STATE $\hat g_t\gets-\nabla_\theta\,\frac{1}{P}\sum_{\mathbf{q}}\mathcal{J}_{\mathbf{q}}(\theta)$ at $\theta=\theta_t$
\STATE $m_t\gets\beta_1 m_{t-1}+(1-\beta_1)\,\hat g_t$,\ \ $\hat m_t\gets m_t/(1-\beta_1^{\,t})$
\STATE $v_t\gets\beta_2 v_{t-1}+(1-\beta_2)\,\hat g_t^{\,2}$,\ \ $\hat v_t\gets v_t/(1-\beta_2^{\,t})$
\STATE \new{$S^{\mathrm{AGN}}_t\gets\sum_{q}\sum_{i\le G_q}\hat A_{q,i}^{2}$}
\STATE \new{$\hat S^{\mathrm{base}}_t\gets\sum_{q}\sum_{i\le G}\big(R(\mathbf{q},\mathbf{o}_{q,i})-\overline{R}_{\mathbf q}\big)^{2}$ if $t\le\tau$, else $\frac{G-1}{s-1}\sum_{q}\sum_{i\le s}\big(R(\mathbf{q},\mathbf{o}_{q,i})-\overline{R}^{\,s}_{\mathbf q}\big)^{2}$}
\STATE \mcut{$b_t\gets S^{\mathrm{AGN}}_t\big/\hat S^{\mathrm{base}}_t$} \COMMENT{\mcut{AGN's update-noise variance as a fraction of Dr.~GRPO's; it is 1 up to $\tau$}}
\STATE \new{$E^{\mathrm{AGN}}_t\gets\beta_2 E^{\mathrm{AGN}}_{t-1}+(1-\beta_2)\,S^{\mathrm{AGN}}_t$}
\STATE \new{$E^{\mathrm{base}}_t\gets\beta_2 E^{\mathrm{base}}_{t-1}+(1-\beta_2)\,\hat S^{\mathrm{base}}_t$}
\STATE \new{$\hat v^{\mathrm{base}}_t\gets\hat v_t\,E^{\mathrm{base}}_t\big/E^{\mathrm{AGN}}_t$}
\STATE $\theta_{t+1}\gets\theta_t-\eta\,\hat m_t\big/\sqrt{\new{\hat v^{\mathrm{base}}_t}}$
\STATE \new{$H_t\gets$ mean per-token entropy of the update's answers,\ \ $\bar H_t\gets(1-\alpha)\,\bar H_{t-1}+\alpha H_t$}
\IF{\new{$\tau=\infty$ and $t>w$ and $\bar H_{t-w}-\bar H_t<\rho\,(H_0-\bar H_t)$}}
\STATE \new{$\tau\gets t$} \COMMENT{\new{AGN acts from update $t+1$}}
\STATE \mcut{Save the checkpoint $(\theta_{t+1},\,m_t,\,v_t)$ and the data loader's position}
\ENDIF
\ENDFOR
\STATE \mcut{$(\theta_{\tau+1},\,m_\tau,\,v_\tau)\gets$ the saved checkpoint, and restore the data loader's position}
\FOR[\mcut{the matched cut}]{$t=\tau+1$ {\bfseries to} $T$}
\STATE Draw $P$ training prompts \mcut{(the same as AGN's at update $t$)} and set $\theta_{\mathrm{old}}\gets\theta_t$
\STATE $\forall$ prompt $\mathbf{q}$, $\forall$ answer $i\le G$: sample $\mathbf{o}_{q,i}\sim\pi_{\theta_{\mathrm{old}}}(\cdot\mid\mathbf{q})$
\STATE $\hat A_{q,i}\gets R(\mathbf{q},\mathbf{o}_{q,i})-\overline{R}_{\mathbf q}$\ \ $\forall$ prompt $\mathbf{q}$, $\forall$ answer $i\le G$
\STATE $\mathcal{J}_{\mathbf{q}}(\theta)\gets\frac{1}{G}\sum_{i=1}^{G}\sum_{k=1}^{|\mathbf{o}_{q,i}|}\min\!\big[\,r_{q,i,k}(\theta)\,\hat A_{q,i},\ \operatorname{clip}\big(r_{q,i,k}(\theta),\,1-\epsilon,\,1+\epsilon\big)\,\hat A_{q,i}\big]$\ \ $\forall$ prompt $\mathbf{q}$
\STATE $\hat g_t\gets-\nabla_\theta\,\frac{1}{P}\sum_{\mathbf{q}}\mathcal{J}_{\mathbf{q}}(\theta)$ at $\theta=\theta_t$
\STATE $m_t\gets\beta_1 m_{t-1}+(1-\beta_1)\,\hat g_t$,\ \ $\hat m_t\gets m_t/(1-\beta_1^{\,t})$
\STATE $v_t\gets\beta_2 v_{t-1}+(1-\beta_2)\,\hat g_t^{\,2}$,\ \ $\hat v_t\gets v_t/(1-\beta_2^{\,t})$
\STATE \mcut{$\eta_t\gets\eta\sqrt{b_t}$}
\STATE $\theta_{t+1}\gets\theta_t-\mcut{\eta_t}\,\hat m_t\big/\sqrt{\hat v_t}$
\ENDFOR
\end{algorithmic}
\vspace{2pt}
\par\noindent\begin{minipage}{\linewidth}\scriptsize
$P$ prompts per update, $G$ Dr.~GRPO's group size and $s$ the screen.
$\mathcal{D}$ and $\mathcal{U}$ are the decided and undecided prompts of the update, and $\sum_q G_q\le PG$.
$\mathbf{o}_{q,i}$, $i=1,\ldots,G_q$, are the answers of prompt $\mathbf{q}$ in the order sampled, $\overline{R}_{\mathbf q}$ is the mean reward of its $G_q$ answers ($G$ in the second loop), and $\overline{R}^{\,s}_{\mathbf q}$ that of its $s$ screen answers.
$r_{q,i,k}(\theta)$ is the probability ratio between $\pi_\theta$ and $\pi_{\theta_{\mathrm{old}}}$ at token $k$ of answer $\mathbf{o}_{q,i}$ (Equation~\eqref{eq:grpo}), and $\epsilon$ the clipping threshold.
$H_t$ is the per-token entropy of the update's answers, $\bar H_t$ its EMA with weight $\alpha$, and $H_0$ the mean of $H_1$ to $H_3$.
$\hat m_t$ and $\hat v_t$ are AdamW's bias-corrected moments, and AdamW's stability constant, weight decay and gradient clipping are omitted.
Decided prompts have zero advantages, so $S^{\mathrm{AGN}}_t$ is the sum over $\mathcal{U}$.
$\hat S^{\mathrm{base}}_t$ estimates the sum that Dr.~GRPO's advantages would have on the same prompts with $G$ answers each, and $\hat v^{\mathrm{base}}_t$ the second moment that Dr.~GRPO's gradient would have.
The ratio $b_t$ is AGN's update-noise variance as a fraction of Dr.~GRPO's at update $t$ (Appendix~\ref{app:energy}).
The update-noise variance of an update scales with the square of its learning rate, so with $\eta\sqrt{b_t}$ the matched cut has AGN's update-noise variance at every update.
The expected update scales with the learning rate, so the matched cut's is multiplied by $\sqrt{b_t}$, while AGN keeps Dr.~GRPO's.
In the second loop $\theta_t$, $\hat g_t$, $m_t$ and $v_t$ are the matched cut's own, which replace AGN's from update $\tau+1$ on.
The matched cut needs AGN's run to finish first, so it is a reference, not a method. The second loop resumes the data loader from the position saved at $\tau$, so at every update it draws the same prompts as AGN's run, and only the answers differ.
\end{minipage}
\end{algorithm}

\newpage

\end{document}